\documentclass[letterpaper]{article} 
\usepackage[preprint]{aaai2027}
\usepackage[hyphens]{url} 
\usepackage{graphicx} 
\usepackage{amsmath,amssymb}
\usepackage{booktabs,colortbl}
\usepackage{array}
\usepackage{multirow}
\usepackage{needspace}
\definecolor{tablegray}{gray}{0.91}
\definecolor{venuegray}{gray}{0.45}
\definecolor{oursrow}{RGB}{255,244,235}
\newcommand{\tableonevenue}[1]{{\tiny\color{venuegray}(#1)}}
\newcommand{\tabletwovenue}[1]{{\fontsize{7.7pt}{8pt}\selectfont\color{venuegray}(#1)}}
\usepackage{natbib} 
\usepackage{caption} 
\newcommand{\projecturl}[1]{%
  \mbox{%
    \pdfstartlink attr {/Border [0 0 0]}
      user {/Subtype /Link /A << /S /URI /URI (\pdfescapestring{#1}) >>}%
    \textcolor[RGB]{21,78,133}{\url{#1}}\pdfendlink
  }%
}

\newcommand{\appsection}[2]{%
  \Needspace{8\baselineskip}%
  \section*{#1. #2}%
}
\newcommand{\appsubsection}[2]{%
  \Needspace{6\baselineskip}%
  \subsection*{#1 #2}%
}
\newcommand{\appsubsubsection}[2]{%
  \Needspace{4\baselineskip}%
  \subsubsection*{#1 #2}\mbox{}\par%
}

\newcommand*{\QContactEmail}{}
\newcommand*{\QEqualNote}{Equal contribution.}
\newcommand*{\QAuthors}[3]{Mu Qiao#1, Jie Yin#2, Yunzhi Zhuge#3, Lu Zhang, Huchuan Lu}
\newcommand*{\QAffiliation}{Dalian University of Technology}
\newcommand*{\QAffiliationBlock}{\QAffiliation\ifx\QContactEmail\empty\else\\\texttt{\QContactEmail}\fi}

\title{From Tokens to Physical Evidence: Query-Aware Visual Compression for Efficient 3D-VLMs}
\author{\QAuthors{\thanks{\QEqualNote}}{\protect\footnotemark[1]}{\corresponding}}
\affiliations{\QAffiliationBlock}

\begin{document}

\maketitle

\begin{abstract}
Multi-view 3D vision-language models (3D-VLMs) typically represent scenes with long visual token sequences, leading to substantial inference overhead. Existing 3D-aware compression methods mainly rely on geometry and visual similarity, but often overlook query relevance across views and conflate semantically similar yet spatially distinct evidence. To address these limitations, we propose \textbf{Q3DPress}, a two stage framework that shifts the compression unit from individual visual tokens to \emph{query-aware physical evidence}. In Stage I, Query-Aware Group Selection (QGS) organizes spatially aligned observations into physical-evidence groups and estimates their query-conditioned necessity using a closed-form group-removal score, while Anchored Group Fusion (AGF) consolidates complementary observations within each selected group into an anchored evidence token. In Stage II, Spatial-Aware Redundancy Pruning (SRP) removes inter-group redundancy by jointly considering semantic similarity, query-aware necessity, and 3D distance, thereby preserving spatially distinct instances. Extensive experiments on two representative 3D-VLMs demonstrate consistent effectiveness under aggressive compression. At 10\% token retention, Q3DPress preserves 95.4\% and 89.5\% of the original performance on Video-3D-LLM and VLM-3R, respectively, outperforming the strongest competing compressors by 5.7 and 2.9 percentage points.
The project page and source code can be found at \projecturl{https://qiaomu0516.github.io/Q3DPress/}.
\end{abstract}

\section{Introduction}
\label{sec:introduction}

Multi-view 3D vision-language models (3D-VLMs) extend multimodal reasoning from individual images to spatially grounded scene understanding, supporting tasks such as 3D object grounding and embodied reasoning~\cite{chen2020scanrefer,azuma2022scanqa,ma2023sqa3d}. Recent systems ground multi-view visual tokens in a shared 3D space using explicit geometric inputs or internal reconstruction~\cite{zheng2025video3dllm,fan2026vlm3r}. However, their inference cost grows rapidly with scene coverage because additional views produce longer visual-token sequences. In general 32-frame setting, each input contains 6,272 visual content tokens before compression. Efficiently reducing these tokens without discarding query-relevant spatial information is therefore an important challenge.

\begin{figure*}[t]
    \centering
    \includegraphics[width=\textwidth]{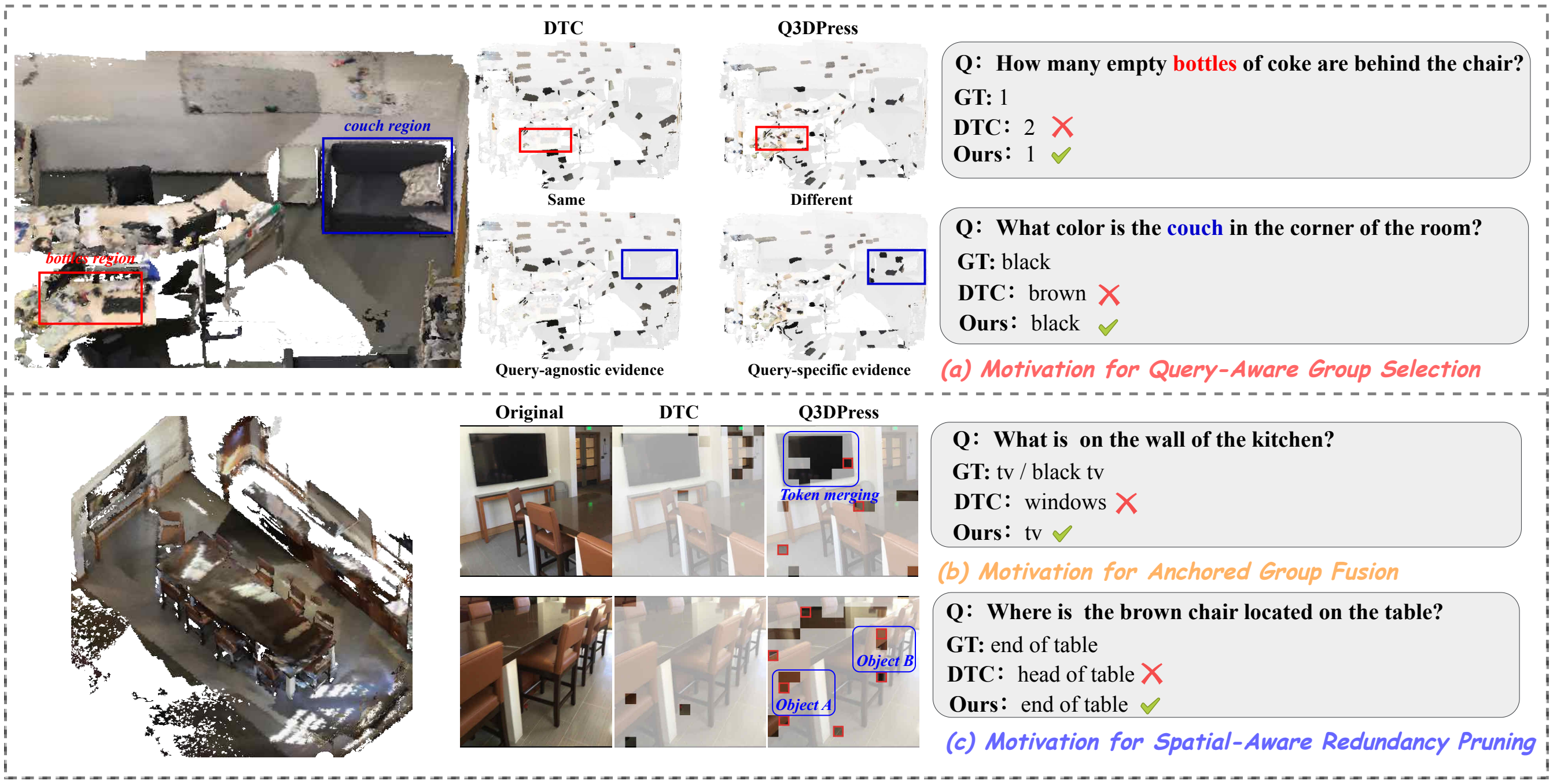}
    \caption{Motivation for the proposed Q3DPress framework. (a) Query-agnostic 3D compression methods such as DTC~\cite{huang2025dtc} retain the same generic evidence for different queries, whereas Q3DPress preserves query-aware physical evidence. (b) Treating cross-view observations independently may lose complementary cues, whereas AGF fuses each selected group into a single anchored evidence token. (c) Feature similarity may mistake spatially separated but semantically similar instances for redundant evidence, whereas SRP weakens suppression over 3D distance to preserve them.}
    \label{fig:motivation}
\end{figure*}

Visual token compression reduces inference cost by pruning unimportant tokens or merging redundant ones. General-purpose methods such as FastV~\cite{chen2024fastv} and VisionZip~\cite{yang2025visionzip} operate primarily in 2D token or feature space and do not explicitly model cross-view world-space correspondences. Recent 3D-aware methods address this limitation using voxel proximity and visual similarity~\cite{huang2025dtc,baek2026threedzip}. Nevertheless, their compression remain  scene-generic: geometry reveals where an observation is located, and visual similarity indicates what it resembles, but neither identifies the physical regions required by the query. Consequently, queries with different evidence dependences may receive the same compressed scene representation, as illustrated in Fig.~\ref{fig:motivation}(a).

Another key observation is that query relevance in multi-view 3D scenes is structured around physical regions rather than isolated tokens. As shown in Fig. 1(b), observations of the same local region may come from different views and provide complementary cues. Evaluating them independently may underestimate their joint relevance, while retaining only one observation may discard useful view-specific information. Moreover, as shown in Fig. 1(c), observations from spatially separated regions can be semantically similar but provide independent evidence for counting, grounding, or spatial reasoning. Semantic similarity alone may therefore suppress distinct instances as redundant. We refer to observations assigned to the same local 3D region as a \emph{physical-evidence group}. Effective compression should jointly evaluate and consolidate each group while using 3D structure to distinguish redundancy from spatially independent evidence.

{Motivated by these observations, we propose \textbf{Q3DPress}, a training-free framework that compresses multi-view visual tokens into compact, query-aware physical evidence. Q3DPress uses a two stage design: stage I constructs physical evidence through intra-group evidence construction, while stage II removes cross-group redundancy through inter-group evidence reduction. In stage I, \textbf{Query-Aware Group Selection (QGS)} organizes spatially aligned observations into physical-evidence groups and estimates each group’s necessity using a closed-form removal score. The score measures the change in selected text-side attention outputs induced by removing the entire group, avoiding repeated decoder passes over individual candidates. \textbf{Anchored Group Fusion (AGF)} then consolidates each retained group into a single evidence token via query-aware attention, while preserving its spatial metadata through an anchor observation. In stage II, \textbf{Spatial-Aware Redundancy Pruning (SRP)} removes inter-group redundancy by combining semantic similarity, query-aware necessity, and 3D distance. This prevents spatially distinct yet semantically similar evidence from being incorrectly suppressed. Overall, Q3DPress shifts the basic compression unit from isolated visual tokens to query-aware physical-evidence groups, enabling hierarchical and structure-preserving compression for  3D reasoning.
\looseness=-1
\par}

Our contributions are summarized as follows:

\begin{itemize}
    \item We propose Q3DPress, a training-free 3D compression method guided by a simple principle: \emph{preserve what the query needs in physical space before removing apparent redundancy}. It transforms cross-view tokens into compact, query-aware physical evidence.
    \item We develop an \emph{intra-group evidence construction} mechanism that uses a closed-form group-removal score to jointly evaluate cross-view observations and fuse each selected group into an anchored evidence token without repeated decoder evaluations for group scoring.
    \item We develop an \emph{inter-group evidence reduction} mechanism that combines query-aware necessity with 3D distance to reduce semantic redundancy while avoiding the indiscriminate suppression of similar but distinct instances.
    \item Experiments on two 3D-VLMs across multiple tasks and budgets validate Q3DPress. At 10\% token retention, it preserves 95.4\% and 89.5\% of the original performance, with gains of 5.7 and 2.9 percentage points.

\end{itemize}

\begin{figure*}[t]
    \centering
    \includegraphics[width=\textwidth]{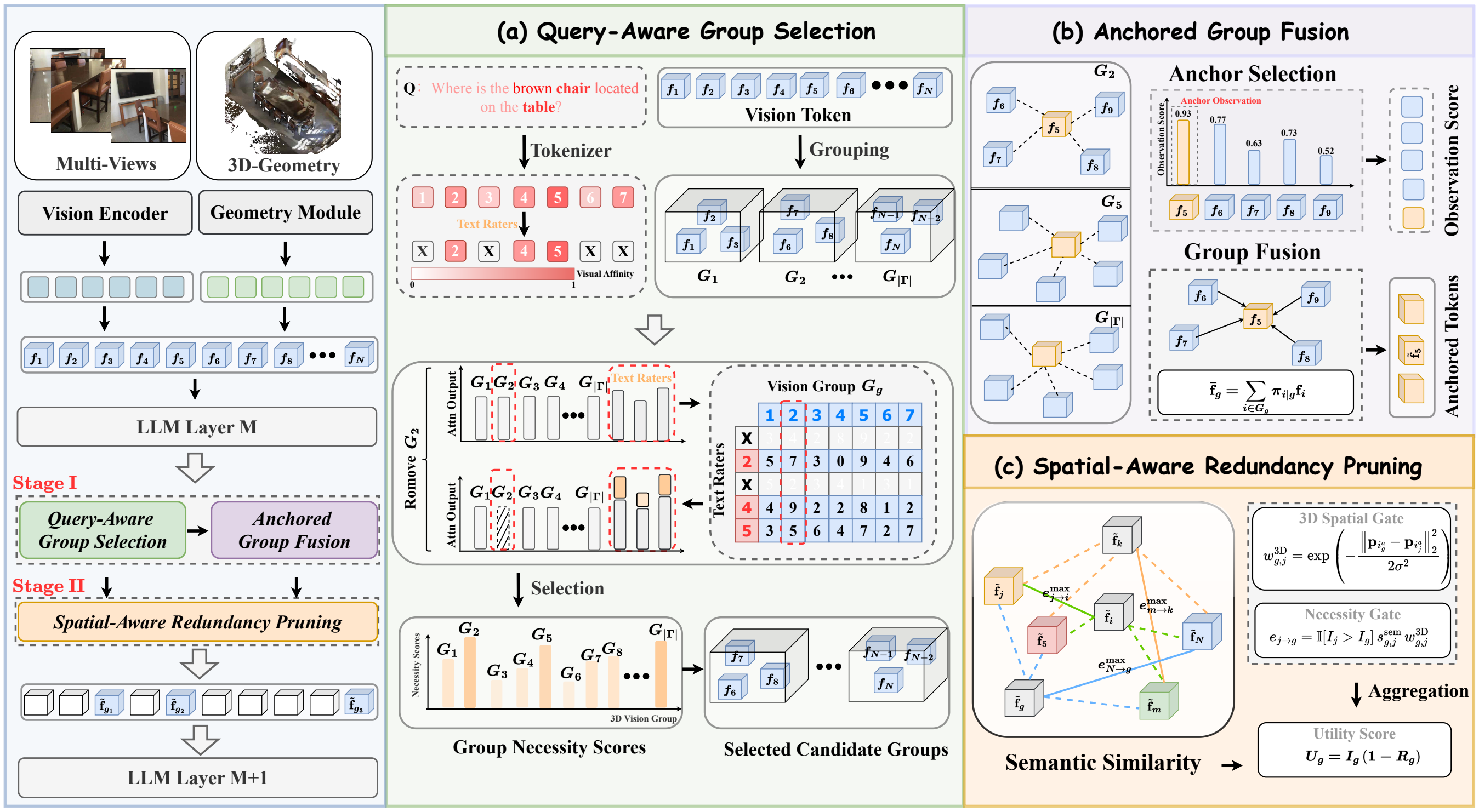}
    \caption{Overview of our proposed Q3DPress framework. Q3DPress consists of three synergistic components organized into two stages: (a) QGS organizes cross-view observations into 3D groups and selects them using a query-aware group-removal score. (b) AGF consolidates each selected group's observations into a single anchored evidence token. (c) SRP removes inter-group redundancy using semantic similarity and 3D distance while preserving spatially distinct instances. With these components, Q3DPress enables efficient visual token compression while preserving query-aware physical evidence for 3D reasoning.}
    \label{fig:overview}
\end{figure*}

\newcommand{\videothreedllmresultstable}{%
\begin{table*}[t]
\centering
\scriptsize
\setlength{\tabcolsep}{2.6pt}
\renewcommand{\arraystretch}{0.95}
\resizebox{\textwidth}{!}{%
\begin{tabular}{@{}l c *{11}{c}@{}}
\toprule
\multirow{2}{*}{Method} & \multirow{2}{*}{3D-aware}
& \multicolumn{2}{c}{ScanRefer}
& \multicolumn{2}{c}{Multi3DRefer}
& \multicolumn{2}{c}{Scan2Cap}
& \multicolumn{2}{c}{ScanQA}
& SQA3D
& \multicolumn{2}{c}{Avg. $\uparrow$} \\
\cmidrule(lr){3-4}\cmidrule(lr){5-6}\cmidrule(lr){7-8}\cmidrule(lr){9-10}\cmidrule(lr){11-11}\cmidrule(lr){12-13}
& & All@0.25 & All@0.5 & All@0.25 & All@0.5
& BLEU-4 & CIDEr & CIDEr & EM & All & Score & \% \\
\midrule
\rowcolor{tablegray}\multicolumn{13}{c}{\textit{32 Frames, All 6272 Tokens}} \\
\textbf{Video-3D-LLM}\tableonevenue{CVPR25} & N/A & 58.21 & 51.79 & 57.41 & 52.13 & 41.40 & 84.29 & 102.04 & 30.14 & 58.45 & 59.5 & 100 \\
\midrule
\rowcolor{tablegray}\multicolumn{13}{c}{\textit{32 Frames, Retain 627 Tokens ($\downarrow$90\%, keep=0.10)}} \\
FastV\tableonevenue{ECCV24}      & $\times$     & \underline{55.98} & \underline{49.59} & 50.62 & 46.16 & 35.12 & 55.09 & 87.86 & 25.75 & 54.45 & 51.2 & 87.1 \\
VisPruner\tableonevenue{ICCV25}  & $\times$     & 55.68 & 49.43 & 52.65 & 47.85 & 35.40 & 58.28 & \underline{91.80} & \underline{27.44} & \underline{55.58} & 52.7 & 89.5 \\
VisionZip\tableonevenue{CVPR25}  & $\times$     & 55.56 & 49.33 & \underline{52.71} & \underline{48.07} & \underline{36.09} & 60.11 & 91.46 & 26.99 & 55.50 & \underline{52.9} & \underline{89.7} \\
DTC\tableonevenue{CVPR25}        & $\checkmark$ & 55.15 & 48.96 & 49.71 & 45.43 & 35.91 & \underline{60.38} & 90.55 & 26.67 & 54.50 & 51.9 & 88.0 \\
3DZip\tableonevenue{ECCV26}      & $\checkmark$ & 54.88 & 48.78 & 51.90 & 47.23 & 32.41 & 45.16 & 87.43 & 26.03 & 54.05 & 49.8 & 85.1 \\
\rowcolor{oursrow}\textbf{Q3DPress} & $\checkmark$ & \textbf{57.00} & \textbf{50.68} & \textbf{55.58} & \textbf{50.53} & \textbf{39.05} & \textbf{72.02} & \textbf{97.78} & \textbf{28.88} & \textbf{56.95} & \textbf{56.5} & \textbf{95.4} \\
\midrule
\rowcolor{tablegray}\multicolumn{13}{c}{\textit{32 Frames, Retain 314 Tokens ($\downarrow$95\%, keep=0.05)}} \\
FastV\tableonevenue{ECCV24}      & $\times$     & \underline{55.43} & \underline{49.21} & 46.59 & 42.47 & 33.53 & 43.71 & 79.60 & 23.12 & 52.23 & 47.3 & 81.1 \\
VisPruner\tableonevenue{ICCV25}  & $\times$     & 54.99 & 48.90 & 47.85 & 43.62 & 33.37 & \underline{50.71} & 85.33 & 25.26 & 52.86 & \underline{49.2} & \underline{83.8} \\
VisionZip\tableonevenue{CVPR25}  & $\times$     & 54.89 & 48.72 & 44.92 & 41.01 & 33.66 & 48.87 & 83.17 & 24.32 & 52.74 & 48.0 & 81.9 \\
DTC\tableonevenue{CVPR25}        & $\checkmark$ & 54.22 & 48.10 & 43.98 & 40.13 & \underline{33.76} & 48.78 & 85.20 & 25.39 & \underline{53.20} & 48.1 & 82.0 \\
3DZip\tableonevenue{ECCV26}      & $\checkmark$ & 54.55 & 48.35 & \underline{49.17} & \underline{44.71} & 31.30 & 38.66 & \underline{85.82} & \underline{25.58} & 53.05 & 47.9 & 82.2 \\
\rowcolor{oursrow}\textbf{Q3DPress} & $\checkmark$ & \textbf{56.45} & \textbf{50.06} & \textbf{53.62} & \textbf{48.79} & \textbf{37.35} & \textbf{65.41} & \textbf{96.31} & \textbf{28.34} & \textbf{56.18} & \textbf{54.7} & \textbf{92.6} \\
\midrule
\rowcolor{tablegray}\multicolumn{13}{c}{\textit{32 Frames, Retain 157 Tokens ($\downarrow$97.5\%, keep=0.025)}} \\
FastV\tableonevenue{ECCV24}      & $\times$     & \underline{54.89} & \underline{48.85} & 41.30 & 37.98 & 32.25 & 36.52 & 75.13 & 21.50 & 49.93 & 44.3 & 76.1 \\
VisPruner\tableonevenue{ICCV25}  & $\times$     & 54.19 & 47.94 & 38.17 & 35.06 & \underline{32.41} & \underline{44.38} & 80.16 & 23.23 & 50.81 & 45.2 & 77.0 \\
VisionZip\tableonevenue{CVPR25}  & $\times$     & 54.07 & 47.80 & 37.12 & 33.95 & 32.04 & 42.09 & 76.67 & 21.88 & 51.35 & 44.1 & 75.3 \\
DTC\tableonevenue{CVPR25}        & $\checkmark$ & 53.89 & 47.73 & 37.78 & 34.76 & 32.18 & 41.27 & 80.13 & 23.53 & 50.58 & 44.6 & 76.3 \\
3DZip\tableonevenue{ECCV26}      & $\checkmark$ & 54.22 & 47.98 & \underline{44.58} & \underline{40.91} & 31.31 & 36.20 & \underline{83.22} & \underline{24.43} & \underline{52.37} & \underline{46.1} & \underline{79.2} \\
\rowcolor{oursrow}\textbf{Q3DPress} & $\checkmark$ & \textbf{55.69} & \textbf{49.48} & \textbf{50.24} & \textbf{45.89} & \textbf{35.43} & \textbf{56.93} & \textbf{91.46} & \textbf{26.63} & \textbf{54.45} & \textbf{51.8} & \textbf{87.9} \\
\bottomrule
\end{tabular}
}%
\caption{Performance comparison on Video-3D-LLM. Avg. Score averages the nine task metrics, while \% reports performance retained relative to the uncompressed model. Best and second pruned results are highlighted.}
\label{tab:video3dllm_results}
\end{table*}
}

\newcommand{\vlmthreeresultstable}{%
\begin{table*}[t]
\centering
\small
\setlength{\tabcolsep}{12pt}
\renewcommand{\arraystretch}{1.22}
\resizebox{\textwidth}{!}{%
\begin{tabular}{@{}l c *{8}{c}@{}}
\toprule
\multirow{2}{*}{Method} & \multirow{2}{*}{3D-aware}
& \multicolumn{2}{c}{VSI}
& \multicolumn{2}{c}{ScanQA}
& SQA3D
& OpenEQA
& \multicolumn{2}{c}{Avg. $\uparrow$} \\
\cmidrule(lr){3-4}\cmidrule(lr){5-6}\cmidrule(lr){7-7}\cmidrule(lr){8-8}\cmidrule(lr){9-10}
& & NA & MCA & CIDEr & EM & All & Acc. & Score & \% \\
\midrule
\rowcolor{tablegray}\multicolumn{10}{c}{\textit{32 Frames, All 6272 Tokens}} \\
\textbf{VLM-3R}\tabletwovenue{CVPR26} & N/A & 64.06 & 57.88 & 86.01 & 27.72 & 48.14 & 53.94 & 56.3 & 100 \\
\midrule
\rowcolor{tablegray}\multicolumn{10}{c}{\textit{32 Frames, Retain 627 Tokens ($\downarrow$90\%, keep=0.10)}} \\
FastV\tabletwovenue{ECCV24}      & $\times$     & 52.00 & 40.06 & \underline{77.87} & \underline{25.41} & 45.35 & 45.14 & 47.6 & 85.1 \\
VisPruner\tabletwovenue{ICCV25}  & $\times$     & 51.18 & 46.71 & 73.08 & 23.72 & \underline{45.58} & \textbf{48.04} & 48.1 & 85.8 \\
VisionZip\tabletwovenue{CVPR25}  & $\times$     & 49.84 & 44.67 & 70.22 & 22.70 & 43.56 & 43.35 & 45.7 & 81.6 \\
DTC\tabletwovenue{CVPR25}        & $\checkmark$ & \underline{54.78} & \underline{48.00} & 73.63 & 24.02 & \underline{45.58} & 45.57 & \underline{48.6} & \underline{86.6} \\
3DZip\tabletwovenue{ECCV26}      & $\checkmark$ & 47.30 & 39.79 & 71.42 & 23.38 & 43.11 & 44.15 & 44.9 & 80.2 \\
\rowcolor{oursrow}\textbf{Q3DPress} & $\checkmark$ & \textbf{57.38} & \textbf{48.07} & \textbf{78.18} & \textbf{25.52} & \textbf{45.75} & \underline{46.59} & \textbf{50.2} & \textbf{89.5} \\
\midrule
\rowcolor{tablegray}\multicolumn{10}{c}{\textit{32 Frames, Retain 314 Tokens ($\downarrow$95\%, keep=0.05)}} \\
FastV\tabletwovenue{ECCV24}      & $\times$     & 48.48 & 42.00 & \textbf{74.76} & \textbf{24.24} & 43.88 & 40.59 & 45.7 & 81.5 \\
VisPruner\tabletwovenue{ICCV25}  & $\times$     & 47.51 & 42.41 & 66.35 & 21.54 & \underline{44.08} & \underline{44.16} & 44.3 & 79.3 \\
VisionZip\tabletwovenue{CVPR25}  & $\times$     & 48.06 & 42.99 & 65.99 & 21.20 & 42.54 & 38.08 & 43.1 & 76.9 \\
DTC\tabletwovenue{CVPR25}        & $\checkmark$ & \underline{52.48} & \underline{44.25} & 70.18 & 22.84 & 43.36 & 42.77 & \underline{46.0} & \underline{82.0} \\
3DZip\tabletwovenue{ECCV26}      & $\checkmark$ & 47.23 & 39.96 & 70.37 & 22.89 & 42.88 & 42.54 & 44.3 & 79.2 \\
\rowcolor{oursrow}\textbf{Q3DPress} & $\checkmark$ & \textbf{53.78} & \textbf{45.80} & \underline{73.20} & \underline{23.70} & \textbf{44.39} & \textbf{45.13} & \textbf{47.7} & \textbf{84.9} \\
\midrule
\rowcolor{tablegray}\multicolumn{10}{c}{\textit{32 Frames, Retain 157 Tokens ($\downarrow$97.5\%, keep=0.025)}} \\
FastV\tabletwovenue{ECCV24}      & $\times$     & 47.44 & 40.34 & \underline{70.32} & 22.27 & \textbf{43.25} & 37.06 & 43.4 & 77.4 \\
VisPruner\tabletwovenue{ICCV25}  & $\times$     & 47.55 & 39.02 & 64.77 & 20.56 & 42.85 & 39.73 & 42.4 & 75.6 \\
VisionZip\tabletwovenue{CVPR25}  & $\times$     & 47.54 & 38.99 & 59.86 & 18.76 & 40.01 & 35.09 & 40.0 & 71.2 \\
DTC\tabletwovenue{CVPR25}        & $\checkmark$ & \textbf{51.56} & \underline{40.67} & 67.77 & 21.69 & 42.34 & 40.43 & \underline{44.1} & \underline{78.5} \\
3DZip\tabletwovenue{ECCV26}      & $\checkmark$ & 47.35 & 39.18 & 68.79 & \underline{22.33} & 41.57 & \underline{40.88} & 43.3 & 77.4 \\
\rowcolor{oursrow}\textbf{Q3DPress} & $\checkmark$ & \underline{50.57} & \textbf{41.23} & \textbf{70.95} & \textbf{22.74} & \underline{42.97} & \textbf{41.70} & \textbf{45.0} & \textbf{80.2} \\
\bottomrule
\end{tabular}
}%
\caption{Performance comparison on VLM-3R. Avg. Score averages six task metrics, while \% reports retained performance relative to the uncompressed model.}
\label{tab:vlm3r_results}
\end{table*}
}

\begingroup
\setlength{\parskip}{0pt}
\section{Related Work}
\label{sec:related_work}

{\looseness=-1
\noindent\textbf{3D Vision-Language Models.} Recent 3D-VLMs support diverse spatial reasoning tasks~\cite{shan2026threedsceneq,shan2026mmcot3}, with many methods augmenting pretrained image or video VLMs with geometry.
Existing methods mainly follow two paradigms: explicit geometric inputs or internal 3D reconstruction. Explicit-input methods include SpatialRGPT~\cite{cheng2024spatialrgpt}, Video-3D-LLM~\cite{zheng2025video3dllm}, and LLaVA-3D~\cite{zhu2025llava3d}, spanning depth-enhanced images to geometry-grounded multi-view and video inputs. Internal-reconstruction methods, such as Spatial-MLLM~\cite{wu2025spatialmllm}, VG LLM~\cite{zheng2025vgllm}, and VLM-3R~\cite{fan2026vlm3r}, infer 3D structure from RGB and encode it as geometry-aware features or tokens. In both paradigms, increasing scene coverage produces longer 3D-aware visual sequences, making token control critical for efficient inference.\par}

\noindent\textbf{Visual Token Compression.} General-purpose visual token compression methods mainly reduce tokens based on importance or redundancy. FastV~\cite{chen2024fastv} and SparseVLM~\cite{zhang2025sparsevlm} use attention or instruction relevance to guide token pruning, while VisPruner~\cite{zhang2025vispruner} and VisionZip~\cite{yang2025visionzip} exploit visual-feature relationships for representative token selection or redundancy merging. However, these methods operate mainly in 2D attention or feature spaces and do not explicitly model cross-view observations of the same physical region.

Recent 3D-aware methods incorporate geometric cues into token compression. For merging, ToSA~\cite{huang2025tosa} combines feature similarity with depth-derived spatial cues, DTC~\cite{huang2025dtc} groups multi-view tokens in voxel space using spatial proximity and semantics, and 3DZip~\cite{baek2026threedzip} integrates voxelization, anchor selection, and spatially constrained merging. For pruning, SeGPruner~\cite{li2026segpruner} retains salient and spatially diverse tokens, while Geo3DPruner~\cite{li2026geo3dpruner} performs representative selection within voxels followed by cross-voxel diversity pruning. Overall, these methods highlight the value of explicit 3D structure for cross-view redundancy reduction, yet their criteria remain largely driven by geometry and visual features.

\endgroup
\section{Method}
\label{sec:method}
\textbf{Overview.} As shown in Fig.~\ref{fig:overview}, Q3DPress is a training-free framework that compresses multi-view observations by treating \emph{physical evidence}, rather than individual visual tokens, as the compression unit. Given a text query and visual tokens grounded in a shared 3D space, Q3DPress follows a two stage \emph{construct-then-reduce} pipeline. In Stage I, \textbf{Query-Aware Group Selection (QGS)} jointly evaluates spatially aligned cross-view observations as groups, while \textbf{Anchored Group Fusion (AGF)} consolidates each retained group into one anchored evidence token, yielding compact query-aware physical evidence. In Stage II, \textbf{Spatial-Aware Redundancy Pruning (SRP)} further removes inter-group redundancy using query-aware necessity and 3D structure while preserving spatially distinct instances. The compressed evidence is then forwarded to subsequent LLM layers for 3D reasoning.

\subsection{Query-Aware Group Selection}
\label{sec:qgs}

{\sloppy
Existing 3D-aware compressors mainly rely on geometry and visual similarity, making compression largely query-agnostic. Moreover, independently scoring tokens from the same physical region may underestimate their joint relevance to the  query. QGS addresses both issues by first organizing spatially aligned observations into physical-evidence groups and evaluating query-conditioned necessity at group level.
\par}

Let $\mathbf{p}_i$ denote the world-space coordinate of visual token $i$. Using voxel size $\delta$, we assign each token to the voxel obtained by element-wise flooring of $\mathbf{p}_i/\delta$. Tokens assigned to the same voxel form a physical-evidence group $G_g$. Each group thus corresponds to a local 3D region and may contain complementary observations from multiple views. We denote the set of occupied voxel indices by $\Gamma$.

To evaluate these groups with respect to the current query, we follow the visual-affinity criterion~\cite{zhang2025sparsevlm} and select post-visual instruction positions whose mean visual affinity exceeds the average as text raters, denoted by $\mathcal{T}$. Let $\kappa(i)$ map visual token $i$ to its position in the multimodal sequence. For text rater $t$ and attention head $h$, let $A_{t,h,j}$ denote the attention weight assigned to sequence position $j$, $\mathbf{V}_{h,j}$ its value vector, and $\mathbf{o}_{t,h}$ the original attention output. 

For group $G_g$, let $a_{t,h,g}$ denote the total attention mass over its visual tokens and $\mathbf{b}_{t,h,g}$ their attention-weighted value contribution. Removing the entire group and renormalizing the remaining attention yields the group-removal effect:
\begin{equation}
\Delta_{t,h,g}
=\frac{\mathbf{b}_{t,h,g}-a_{t,h,g}\mathbf{o}_{t,h}}
{1-a_{t,h,g}}.
\label{eq:closed_form_removal}
\end{equation}

This removal effect captures more than the attention mass of a group: it also accounts for its Value contribution and the redistribution of attention after group removal. Importantly, it is computed directly from the current forward pass, avoiding an additional decoder evaluation for each candidate group. To make the removal effects comparable across attention heads, we normalize them using the root-mean-square (RMS) magnitude $c_h$ of visual Value vectors in head $h$. The resulting group necessity score is defined as:
\begin{equation}
I_g=\frac{1}{|\mathcal{T}|n_h}
\sum_{t\in\mathcal{T}}
\sum_{h=1}^{n_h}
\frac{\operatorname{RMS}(\Delta_{t,h,g})}{c_h+\epsilon},
\label{eq:necessity_score}
\end{equation}
where $n_h$ is the number of attention heads and $\epsilon>0$ ensures numerical stability. A larger $I_g$ indicates that removing group $G_g$ induces a stronger change at query-relevant text positions, and thus higher query-conditioned necessity.

Based on $I_g$, QGS constructs an intermediate candidate set before redundancy reduction. Let $N$ denote the number of visual content tokens and $K$ the target budget. We set $M=\max(K,\mathrm{round}(0.25N))$ and retain the top-$\min(M,|\Gamma|)$ groups by necessity score as $\mathcal{C}$. Instead of directly pruning to $K$, AGF first consolidates complementary cross-view observations within each candidate group.

\videothreedllmresultstable
\subsection{Anchored Group Fusion}
\label{sec:agf}

QGS identifies query-relevant physical-evidence groups, but each may still contain redundant cross-view observations. Retaining all observations is redundant, while selecting only one may discard complementary cues. Anchored Group Fusion (AGF) therefore merges each candidate group into a single anchored evidence token, preserving complementary visual information and maintaining a valid spatial reference.

Let $\mathbf{f}_i$ denote the hidden state of visual token $i$ at the compression layer. Reusing the text raters and attention weights from QGS, we measure the query relevance of each $i\in G_g$ by averaging its attention over raters and heads:

\begin{equation}
\omega_i
=\frac{1}{|\mathcal{T}|n_h}
\sum_{t\in\mathcal{T}}
\sum_{h=1}^{n_h}
A_{t,h,\kappa(i)},
\label{eq:agf_observation_score}
\end{equation}
where a larger $\omega_i$ indicates stronger query relevance. We select the highest-scoring observation as the anchor $i_g^a$, which provides the sequence position, model position ID, and world-space coordinate $\mathbf{p}_{i_g^a}$ for the fused token. This preserves a valid spatial and positional reference after fusion.

We then normalize the observation scores within each candidate group to obtain query-aware fusion weights:

\begin{equation}
\pi_{i\mid g}
=\frac{\omega_i}
{\sum_{j\in G_g}\omega_j},
\label{eq:agf_fusion_weights}
\end{equation}
where $\pi_{i\mid g}$ serves as the query-aware fusion weight for observation $i$. The fused group state is then computed as:
\begin{equation}
\bar{\mathbf{f}}_g
=\sum_{i\in G_g}
\pi_{i\mid g}\mathbf{f}_i.
\label{eq:agf_fusion}
\end{equation}

To mitigate fusion-induced norm shift, we rescale $\bar{\mathbf{f}}_g$ by the anchor-to-fused norm ratio, yielding the anchored state $\widetilde{\mathbf{f}}_g$. The resulting evidence token uses $\widetilde{\mathbf{f}}_g$ as its hidden state and inherits the anchor's positional and spatial references. Together with the retained QGS score $I_g$, these compact, query-aware evidence tokens form the output of Stage I and are passed to SRP for inter-group redundancy reduction.

\vlmthreeresultstable
\subsection{Spatial-Aware Redundancy Pruning}
\label{sec:srp}
Stage I removes redundancy within each physical-evidence group, yet overlap may remain across groups. Semantic similarity alone is insufficient: similarity is symmetric and cannot determine which group to retain, while semantically similar groups may represent spatially distinct instances. SRP resolves these ambiguities by jointly considering semantic overlap, query-aware necessity, and 3D locality.

For two groups $g,j\in\mathcal{C}$, let $\widetilde{\mathbf{f}}_g$ and $\widetilde{\mathbf{f}}_j$ denote their anchored states, $\mathbf{p}_{i_g^a}$ and $\mathbf{p}_{i_j^a}$ their anchor coordinates, and $I_g$ and $I_j$ their necessity scores. We measure their overlap using cosine similarity $s^{\mathrm{sem}}_{g,j}$, clipped at zero with the norm product lower-bounded by $\epsilon$. To distinguish local redundancy from spatially distinct evidence, we further modulate this similarity by 3D separation using a Gaussian spatial gate:

\begin{equation}
w^{\mathrm{3D}}_{g,j}
=\exp\left(
-\frac{
\left\lVert
\mathbf{p}_{i_g^{a}}-\mathbf{p}_{i_j^{a}}
\right\rVert_2^2
}{2\sigma^2}
\right),
\label{eq:srp_spatial_gate}
\end{equation}
where $|\cdot|_2$ is the Euclidean norm and $\sigma>0$ controls the spatial decay. Nearby groups receive larger gate values and stronger suppression, while the effect decays with 3D distance. This prevents semantically similar but spatially distinct instances from being incorrectly treated as redundant.

Since semantic similarity remains symmetric, the suppression direction is still ambiguous. We resolve this using the QGS necessity scores, allowing a group to suppress another only if it is more query-relevant. The resulting directed suppression score is:

\begin{equation}
r_{j\rightarrow g}
=\mathbb{I}[I_j>I_g]\,
s^{\mathrm{sem}}_{g,j}
w^{\mathrm{3D}}_{g,j},
\label{eq:srp_directed_suppression}
\end{equation}
where $\mathbb{I}[\cdot]$ denotes the indicator function. Suppression is thus both query-ordered and spatially localized: a group is suppressed only when more necessary, semantically similar, and spatially nearby evidence exists. For each candidate $g$, we define its redundancy $R_g$ as the strongest incoming suppression and combine it with query necessity as $U_g=I_g(1-R_g)$. Larger $U_g$ indicates more query-relevant and less redundant.

Given the final budget $K$, SRP retains the top-$\min(K,|\mathcal{C}|)$ groups by $U_g$. Each retained token replaces its original group at the anchor position, while text and structural tokens remain unchanged. The compressed sequence is then passed to subsequent decoder blocks for 3D reasoning.

\setcounter{figure}{2}
\begin{figure*}[!t]
\begin{minipage}[t]{\textwidth}
\vspace{0pt}
\centering
\scriptsize
\setlength{\tabcolsep}{2.0pt}
\renewcommand{\arraystretch}{0.95}
\resizebox{\linewidth}{!}{%
\begin{tabular}{@{}ccccccccccc@{}}
\toprule
\multicolumn{6}{c}{Components}
& \multicolumn{5}{c}{Benchmarks} \\
\cmidrule(lr){1-6}\cmidrule(lr){7-11}
\multicolumn{2}{c}{QGS} & AGF
& \multicolumn{3}{c}{SRP}
& \multicolumn{2}{c}{Scan2Cap}
& \multicolumn{2}{c}{ScanQA}
& Avg. $\uparrow$ \\
\cmidrule(lr){1-2}\cmidrule(lr){3-3}\cmidrule(lr){4-6}
\cmidrule(lr){7-8}\cmidrule(lr){9-10}\cmidrule(lr){11-11}
Group-Removal Score & 3D Grouping & Fusion
& Semantic Similarity & Necessity Order & 3D Decay
& BLEU-4 & CIDEr & CIDEr & EM & Score \\
\midrule
$\checkmark$ & & & & & &
35.68 & 56.97 & 89.97 & 26.52 & 52.29 \\
$\checkmark$ & $\checkmark$ & & & & &
36.27 & 59.29 & 90.15 & 26.74 & 53.11 \\
$\checkmark$ & $\checkmark$ & $\checkmark$ & & & &
36.15 & 59.23 & 91.25 & 27.08 & 53.43 \\
$\checkmark$ & $\checkmark$ & $\checkmark$ & $\checkmark$ & & &
36.66 & 61.65 & 91.22 & 26.59 & 54.03 \\
$\checkmark$ & $\checkmark$ & $\checkmark$ & $\checkmark$ & $\checkmark$ & &
\textbf{37.55} & \underline{64.56} & \underline{94.38} & \underline{27.68} & \underline{56.04} \\
$\checkmark$ & $\checkmark$ & $\checkmark$ & $\checkmark$ & $\checkmark$ & $\checkmark$ &
\underline{37.35} & \textbf{65.41} & \textbf{96.31} & \textbf{28.34} & \textbf{56.85} \\
\bottomrule
\end{tabular}}
\captionof{table}{Component-wise ablation of Q3DPress on Video-3D-LLM under 5\% token retention.}
\label{tab:component_ablation}
\end{minipage}
\par\vspace{0.65em}
    \centering
    \includegraphics[width=\textwidth]{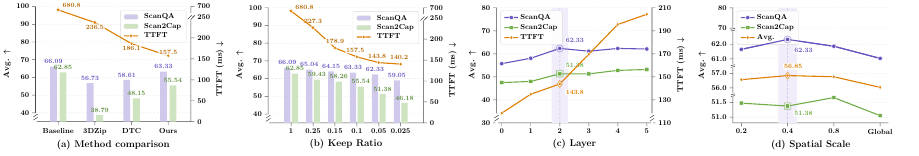}
    \caption{Efficiency and hyperparameter analyses of Q3DPress.}
    \label{fig:hyperparameter_ablation}
\end{figure*}

\begin{figure}[!t]
    \centering
    \includegraphics[width=\columnwidth]{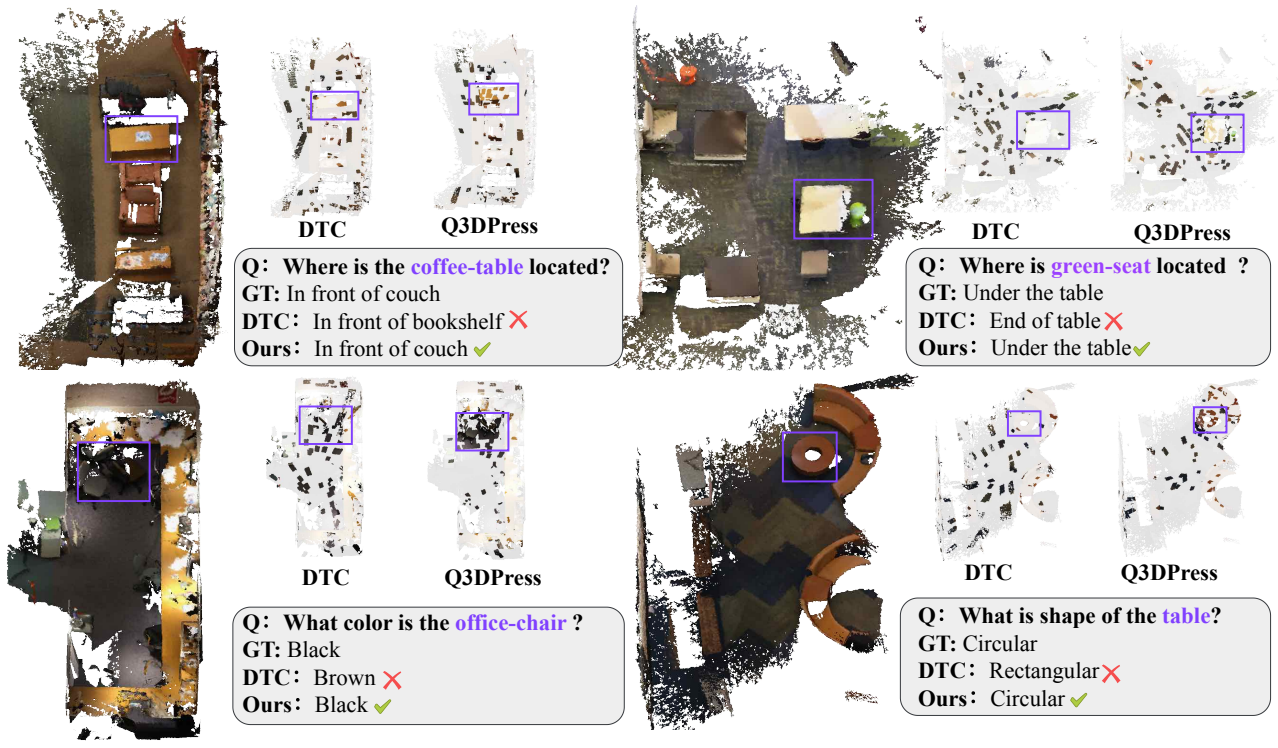}
    \caption{Visualization of physical evidence retained by DTC and Q3DPress. Purple boxes indicate query-relevant regions.}
    \label{fig:qualitative_comparison}
\end{figure}

\section{Experiments}
\label{sec:experiments}

We evaluate Q3DPress on two representative 3D-VLMs with distinct geometric interfaces, \textit{i.e.}, Video-3D-LLM and VLM-3R, across diverse spatial-understanding benchmarks.

\subsection{Experimental Setup}
\label{sec:experimental_setup}

\noindent\textbf{Implementation Details.} Both backbones process 32-frame inputs, yielding 6,272 visual content and 448 structural tokens. Q3DPress performs a single compression step after layer 2. For fair comparison, all methods use the same specified content-token budgets while preserving text and structural tokens. We use $\delta=0.1\,\mathrm{m}$ and $\sigma=0.4\,\mathrm{m}$ for both backbones. For VLM-3R, token-aligned world coordinates are obtained directly from its reconstruction module. Full configurations and details are provided in \textit{\textbf{Appen.~A}}.

\noindent\textbf{Benchmarks.} We evaluate Q3DPress across diverse 3D understanding benchmarks. ScanRefer~\cite{chen2020scanrefer} and Multi3DRefer~\cite{zhang2023multi3drefer} assess single- and multi-object 3D grounding. Scan2Cap~\cite{chen2021scan2cap} evaluates dense 3D captioning, while ScanQA~\cite{azuma2022scanqa} and SQA3D~\cite{ma2023sqa3d} measure scene question answering and situated reasoning. VSI-Bench~\cite{yang2025vsibench} focuses on spatial reasoning from multi-view observations, and OpenEQA~\cite{majumdar2024openeqa} evaluates embodied question answering in real-world environments. Together, these benchmarks examine whether Q3DPress generalizes across different 3D-VLM architectures and spatial-understanding tasks.

\subsection{Main Results}
\label{sec:main_results}

\noindent\textbf{Video-3D-LLM.} Table~\ref{tab:video3dllm_results} shows that Q3DPress achieves the best results on all nine metrics at all three retention ratios. It preserves 95.4\%, 92.6\%, and 87.9\% of the uncompressed model's performance at 10\%, 5\%, and 2.5\% retention, outperforming the strongest baselines by 5.7, 8.8, and 8.7 percentage points, respectively. The gains are especially pronounced on Scan2Cap CIDEr and remain consistent on Multi3DRefer as the token budget decreases. Overall, these results demonstrate robust query-aware physical-evidence compression under aggressive visual token budgets.

\noindent\textbf{VLM-3R.} Table~\ref{tab:vlm3r_results} shows that Q3DPress best average performance across all retention ratios. It preserves 89.5\%, 84.9\%, and 80.2\% of the uncompressed model's performance at 10\%, 5\%, and 2.5\% retention, outperforming the strongest baselines by 2.9, 2.9, and 1.7 percentage points, respectively. These consistently span VSI-Bench, ScanQA, and OpenEQA with different evaluation targets. Together with the Video-3D-LLM results, they demonstrate robust generalization across 3D-VLMs. Results under fewer input views (16 and 8 frames) are provided in \textit{\textbf{Appen.~C}}.

\subsection{Ablation Studies}
\label{sec:ablation_studies}

\noindent\textbf{Analysis of Key Modules.} Table~\ref{tab:component_ablation} validates the two stage \emph{construct-then-reduce} design of Q3DPress. Starting from the query-aware Group-Removal Score alone (52.29), adding 3D Grouping improves the average score to 53.11 (+0.82), confirming the benefit of organizing cross-view observations into physical-evidence groups. Further enabling AGF raises the score to 53.43 (+0.32), showing the value of consolidating complementary intra-group cues. SRP then progressively removes inter-group redundancy: semantic similarity improves the score to 54.03 (+0.60), while necessity ordering yields the largest gain to 56.04 (+2.01) by allowing higher-necessity groups to suppress lower-necessity ones. Finally, 3D decay further increases the score to 56.85 (+0.81) by weakening suppression between spatially distant groups. Overall, these results confirm the complementary roles of query-aware group construction, intra-group fusion, and spatially constrained inter-group pruning.

{\looseness=-1 
\noindent\textbf{Analysis of Efficiency.} Fig.~\ref{fig:hyperparameter_ablation}(a)-(b) evaluates the performance-efficiency trade-off of Q3DPress using language-model-side time to first token (TTFT). As shown in Fig.~\ref{fig:hyperparameter_ablation}(a), Q3DPress achieves the best ScanQA and Scan2Cap performance among the evaluated 3D-aware methods, while reducing TTFT to 157.5 ms, versus 186.1 ms for DTC and 236.5 ms for 3DZip. Fig.~\ref{fig:hyperparameter_ablation}(b) further examines Q3DPress across different token budgets. As the keep ratio decreases from 1.0 to 0.025, TTFT drops from 680.8 to 140.2 ms, with gradual performance degradation. Overall, Q3DPress achieves strong performance-efficiency trade-off and remains robust under aggressive compression. Full comparisons of TTFT, KV-cache size, and peak GPU memory are provided in \textit{\textbf{Appen.~C}}.\par}

\noindent\textbf{Analysis of Hyperparameters.} Figs.~\ref{fig:hyperparameter_ablation}(c) and~\ref{fig:hyperparameter_ablation}(d) examine the effects of the compression layer and the spatial scale $\sigma$ used by SRP, respectively. As shown in Fig.~\ref{fig:hyperparameter_ablation}(c), compressing after Layer 2 (i.e., the third decoder block) provides a favorable trade-off between task performance and inference efficiency, achieving task-average scores of 62.33 on ScanQA and 51.38 on Scan2Cap with a TTFT of 143.8 ms. Compressing earlier further reduces latency but causes larger performance drops, whereas delaying compression to deeper layers increases TTFT with only modest gains. With the voxel size fixed at $0.1\,\mathrm{m}$, Fig.~\ref{fig:hyperparameter_ablation}(d) shows that Q3DPress performs consistently across the tested local spatial scales and achieves the highest overall average score of 56.85 at $\sigma=0.4\,\mathrm{m}$. In contrast, the Global setting ($\sigma\rightarrow\infty$), which removes distance-based locality, performs worse, indicating that local 3D constraints help avoid treating evidence from spatially distinct instances as redundant.

\subsection{Visualization}
\label{sec:visualization_analysis}

Fig.~\ref{fig:qualitative_comparison} compares the physical evidence retained by DTC and Q3DPress. DTC often preserves query-irrelevant evidence, causing errors in attribute and spatial-relation reasoning. In contrast, Q3DPress retains queried objects and relevant relational context. For spatial queries, it preserves both target and reference objects, correctly predicting `in front of the couch' and `under the table'. For attribute queries, it focuses on the queried objects, correctly identifying the office chair as black and the table as circular. Overall, Q3DPress better preserves query-relevant evidence across diverse reasoning tasks. Additional qualitative comparisons are provided in \textit{\textbf{Appen.~D}}.

\section{Conclusion}
\label{sec:conclusion}

In this paper, we revisit visual token compression for 3D-VLMs from the perspective of query-aware physical evidence. We show that effective compression requires not only removing redundant visual tokens, but also jointly evaluating cross-view observations of the same physical region and preserving spatially distinct instances. To this end, we propose \textbf{Q3DPress}, a two-stage framework that transforms multi-view visual tokens into compact, query-aware physical evidence. Specifically, \textbf{Query-Aware Group Selection (QGS)} identifies query-relevant physical-evidence groups using a query-aware closed-form group-removal score. \textbf{Anchored Group Fusion (AGF)} consolidates complementary observations within each selected group into an anchored evidence token. \textbf{Spatial-Aware Redundancy Pruning (SRP)} further removes inter-group redundancy using semantic similarity, query-aware necessity, and 3D distance while preserving spatially distinct instances. Extensive experiments on Video-3D-LLM and VLM-3R across diverse spatial-understanding benchmarks demonstrate that Q3DPress consistently outperforms existing compression methods across different token budgets, including under aggressive compression. Moreover, Q3DPress is training-free and plug-and-play, markedly reducing inference latency and memory overhead without backbone retraining. Extending query-aware physical-evidence compression to dynamic scenes and multi-turn embodied interactions is a promising direction for future work.

\renewcommand{\bibfont}{\small}
\setlength{\bibsep}{2pt plus 0.4pt minus 0.4pt}
\bibliography{paper-refs}

\onecolumn
\appendix

\begin{center}
  {\LARGE\bfseries Appendix\par}
\end{center}

\noindent
This appendix provides additional details and results supporting the main paper. \textit{\textbf{Appen.~A}} describes the experimental setup, \textit{\textbf{Appen.~B}} clarifies method definitions and derivations, and \textit{\textbf{Appen.~C}} reports additional experiments covering score validation, controlled SparseVLM comparison, reduced-view inputs, inference efficiency and timing breakdown, higher budgets with SeGPruner, fusion and voxel ablations, and query-conditioned selection. \textit{\textbf{Appen.~D}} presents qualitative results, \textit{\textbf{Appen.~E}} discusses limitations, and \textit{\textbf{Appen.~F}} addresses broader impacts. Code is available at \url{https://github.com/qiaomu0516/Q3DPress}.

\appsection{A}{Experimental Setup}

\appsubsection{A.1}{Model Architectures}

We evaluate Q3DPress on two multi-view 3D-VLMs with different geometry interfaces. All experiments use released checkpoints and inference pipelines, while Q3DPress leaves the model weights and native geometry modules unchanged.

\appsubsubsection{A.1.1}{Video-3D-LLM}

Video-3D-LLM~\cite{zheng2025video3dllm} associates multi-view visual tokens with explicit world-space geometry obtained from depth maps and camera parameters. We back-project valid depth pixels from each sampled view and average their world coordinates over the image region covered by each visual patch. The resulting coordinates follow the same view-major and patch-major order as the visual content tokens. Only tokens with aligned patch coordinates participate in QGS grouping, while structural tokens remain unchanged throughout the compression process.

\appsubsubsection{A.1.2}{VLM-3R}

VLM-3R~\cite{fan2026vlm3r} derives patch-level world coordinates from RGB inputs through its internal reconstruction module. We apply the same spatial pooling and frame--patch ordering used for the visual features, producing one coordinate triplet for each visual content token. These coordinates are used for QGS grouping and SRP spatial gating. No external depth estimator, pose estimator, or additional geometry network is introduced during inference in any experiment.

\appsubsection{A.2}{Benchmarks}

We evaluate Q3DPress on complementary benchmarks covering 3D grounding, dense captioning, question answering, and spatial reasoning. For each backbone, we follow the official splits, prompts, and metrics; Avg.\ Score averages nine task metrics for Video-3D-LLM and six for VLM-3R, consistent with the main paper.

\textbf{ScanRefer}~\cite{chen2020scanrefer} evaluates single-object 3D grounding from natural-language referring expressions in ScanNet scenes. We report All@0.25 and All@0.5 to measure localization accuracy at two IoU thresholds, testing whether compression preserves object-level geometric evidence.

\textbf{Multi3DRefer}~\cite{zhang2023multi3drefer} extends 3D grounding to expressions referring to zero, one, or multiple target objects. Using All@0.25 and All@0.5, it tests whether compressed representations retain the cues needed to distinguish multiple candidate instances.

\textbf{Scan2Cap}~\cite{chen2021scan2cap} evaluates dense captioning of localized objects in 3D scenes. We report BLEU-4 and CIDEr to measure n-gram precision and consensus with reference descriptions.

\textbf{ScanQA}~\cite{azuma2022scanqa} evaluates open-ended question answering about objects, attributes, and spatial relations in 3D scenes. We report CIDEr and exact match (EM) on both Video-3D-LLM and VLM-3R under the official protocol.

\textbf{SQA3D}~\cite{ma2023sqa3d} evaluates situated question answering from an embodied agent's position and orientation. We report the overall All score on both backbones under the official protocol.

\textbf{VSI-Bench}~\cite{yang2025vsibench} evaluates multi-view spatial reasoning in indoor scenes. We report its numerical-answer (NA) and multiple-choice (MCA) metrics on VLM-3R to test cross-view spatial consistency.

\textbf{OpenEQA}~\cite{majumdar2024openeqa} evaluates open-vocabulary embodied question answering in real-world environments. We report official answer accuracy (Acc.) on VLM-3R.

\FloatBarrier

\appsubsection{A.3}{Implementation Details}

\noindent\textbf{Evaluation protocol.}
For the primary 32-frame setting, we retain 627, 314, and 157 visual content tokens, corresponding to 10\%, 5\%, and 2.5\% retention, respectively. These retention ratios apply only to visual content tokens; text and structural tokens remain unchanged. Avg. Score averages the nine task metrics for Video-3D-LLM and the six task metrics for VLM-3R, while \% reports performance retained relative to the corresponding uncompressed model. Specifically, \% is computed by averaging each compressed-model metric divided by the corresponding uncompressed-model metric. Q3DPress performs a single compression step after Layer 2, \emph{i.e.}, the third decoder block. Given $N$ initial visual content tokens and a final budget $K$, we set the intermediate candidate budget to $M=\max(K,\operatorname{round}(0.25N))$. The shared Q3DPress settings in Table~\ref{tab:appendix_q3dpress_configuration} are fixed across tasks and backbones, while coordinate construction follows each backbone's native geometry interface. Across retention ratios, only the final budget $K$ changes, and $M$ is determined by the same rule above. For each setting, we report results from one complete run over the corresponding official evaluation split.

\begin{center}
\centering
\small
\setlength{\tabcolsep}{6pt}
\renewcommand{\arraystretch}{1.15}
\begin{tabular}{@{}lcc@{}}
\toprule
Configuration & Video-3D-LLM & VLM-3R \\
\midrule
Input frames & \multicolumn{2}{c}{32, uniformly sampled} \\
Initial visual content tokens & \multicolumn{2}{c}{6,272} \\
Backbone structural tokens & \multicolumn{2}{c}{448, always retained} \\
Q3DPress compression point & \multicolumn{2}{c}{After Layer 2 (the third decoder block)} \\
Intermediate candidate rule & \multicolumn{2}{c}{$\max(K,\operatorname{round}(0.25N))$} \\
Intermediate budget $M$ & \multicolumn{2}{c}{1,568 for 32-frame inputs} \\
Final budget $K$ & \multicolumn{2}{c}{627 / 314 / 157} \\
QGS voxel size $\delta$ & \multicolumn{2}{c}{0.1 m} \\
SRP spatial bandwidth $\sigma$ & \multicolumn{2}{c}{0.4 m} \\
Text-position selection & \multicolumn{2}{c}{Per-input above-average visual affinity} \\
Head scale $c_h$ & \multicolumn{2}{c}{Per-input, per-head visual-Value RMS} \\
Fusion mode & \multicolumn{2}{c}{Anchored Group Fusion with query-aware weights} \\
Score aggregation & \multicolumn{2}{c}{Uniform mean over selected positions and all heads} \\
\midrule
Coordinate source & Depth and camera parameters & Internal reconstruction \\
Coordinate frame & World coordinates & Reconstructed world coordinates \\
Coordinate alignment & View--patch order & Pooled frame--patch order \\
\bottomrule
\end{tabular}
\captionof{table}{Q3DPress configurations for Video-3D-LLM and VLM-3R.}
\label{tab:appendix_q3dpress_configuration}
\end{center}

\noindent\textbf{Backbone integration.}
At the compression point, Q3DPress receives the compression-layer hidden states, token-aligned world coordinates, attention rows of the selected text raters, and the corresponding Value vectors. Each retained evidence token replaces its original group at the anchor position and inherits the anchor's sequence position, model position ID, and world-space coordinate. The retained evidence tokens are sorted by their original sequence indices and reinserted together with the unchanged text and structural tokens. The attention mask and model-specific position information are reconstructed according to the retained sequence indices. Q3DPress does not modify the backbone weights or the original geometry pipeline, and all remaining compression operations are shared across the two backbones.

\noindent\textbf{Computing environment.}
The main-paper task-performance evaluations were conducted on Ubuntu 20.04.3 LTS using two NVIDIA A800-SXM4-80GB GPUs on a server equipped with two 64-core AMD EPYC 7H12 CPUs and 1 TiB of system memory. The same software environment was used for both backbones: Python 3.10.20, PyTorch 2.1.2 with CUDA 12.1 and cuDNN 8.9.2, torchvision 0.16.2, Transformers 4.40.0.dev0, Accelerate 0.33.0, and FlashAttention 2.5.8. The host system used NVIDIA driver 535.161.07 and CUDA toolkit 12.2.140. In contrast, all efficiency measurements in Fig.~3 and Sec.~C.4 were collected on a single NVIDIA A800-SXM4-80GB GPU, while the VLM-3R compression-time breakdown in Sec.~C.5 was measured on a single NVIDIA A100-SXM4-80GB GPU.

\appsubsection{A.4}{Comparison Methods}

\appsubsubsection{A.4.1}{Baselines}

\noindent\textbf{General-purpose visual-token compression.}
\textbf{FastV}~\cite{chen2024fastv} uses text-to-visual attention after Layer 2 to rank individual visual tokens and retain the Top-$K$ tokens. \textbf{VisPruner}~\cite{zhang2025vispruner} operates before the LLM and selects individual tokens using saliency- and diversity-guided visual cues. \textbf{VisionZip}~\cite{yang2025visionzip} identifies dominant visual tokens and merges contextual tokens before they enter the LLM. \textbf{SparseVLM}~\cite{zhang2025sparsevlm} progressively sparsifies individual visual tokens across multiple decoder layers; because its sequence length changes throughout the decoder, we discuss its native pipeline separately below and evaluate a controlled same-layer adaptation in Sec.~C.2. These methods do not use explicit 3D coordinates or physical-evidence grouping.

\noindent\textbf{3D-aware compression.}
\textbf{DTC}~\cite{huang2025dtc} uses adaptive 3D voxels to reduce the visual-token sequence before the LLM until the target budget is reached. \textbf{3DZip}~\cite{baek2026threedzip} forms voxel anchors, promotes feature diversity among retained anchors, and spatially merges neighboring features before the LLM. \textbf{SeGPruner}~\cite{li2026segpruner} combines semantic and geometric cues to prune visual tokens before the LLM and is included in our extended comparisons. Q3DPress instead compresses physical-evidence groups once after Layer 2 through group selection, query-aware fusion, and spatial redundancy pruning, then keeps the sequence fixed.

\appsubsubsection{A.4.2}{Matched-Budget Protocol}

Within each backbone, all methods use the same released checkpoint, sampled frames, prompts, and final visual content token budget $K$, while text and structural tokens remain unchanged. General-purpose compressors operate without explicit 3D coordinates, whereas 3D-aware compressors use each backbone's token-aligned coordinates. Table~\ref{tab:appendix_baseline_settings} summarizes the compression point, decision unit, and method-specific configuration. The settings are fixed across tasks and backbones; only $K$ changes across retention ratios. DTC increases its maximum iteration count only when required to reach the target budget. Because each method retains its native compression point, this protocol matches the final visual content token budget rather than the tokens processed by earlier decoder layers.

\begin{table}[ht]
\centering
\small
\setlength{\tabcolsep}{3pt}
\renewcommand{\arraystretch}{1.13}
\begin{tabular}{@{}p{0.12\textwidth}p{0.18\textwidth}p{0.21\textwidth}p{0.43\textwidth}@{}}
\toprule
Method & Compression point & Decision unit & Reported configuration \\
\midrule
FastV & After Layer 2 & Individual token & Text-to-visual attention with Top-$K$ retention. \\
VisPruner & Before the LLM & Individual token & Saliency- and diversity-guided token selection. \\
VisionZip & Before the LLM & Dominant/context token & Dominant-token retention and contextual merging. \\
DTC & Before the LLM & 3D token & Adaptive voxels: $v_{\mathrm{init}}=0.1\,\mathrm{m}$, $\Delta v=0.02\,\mathrm{m}$, $r=0.4$. \\
3DZip & Before the LLM & Voxel anchor & $0.2\,\mathrm{m}$ voxels, diverse anchors, and spatial merging. \\
SeGPruner & Before the LLM & Individual token & Final-block attention, salient ratio $0.3$, geo/sem weight $0.5$. \\
\rowcolor{oursrow}\textbf{Q3DPress} & After Layer 2 & Physical-evidence group & $\delta=0.1\,\mathrm{m}$, $\sigma=0.4\,\mathrm{m}$, $M=\max(K,\operatorname{round}(0.25N))$. \\
\bottomrule
\end{tabular}
\caption{Configurations used for the matched-budget comparisons.}
\label{tab:appendix_baseline_settings}
\end{table}

\FloatBarrier

\appsubsubsection{A.4.3}{SparseVLM Comparison}

Native SparseVLM~\cite{zhang2025sparsevlm} progressively changes the sequence across decoder layers, whereas Q3DPress selects, fuses, and prunes physical-evidence groups once after Layer 2 and fixes the sequence for subsequent blocks. Matching final visual-token counts would leave different intermediate sequence lengths and would not constitute integrated-compute matching. Native SparseVLM is therefore excluded from Tables~1 and~2. Sec.~C.2 reports a controlled SparseVLM-style individual-token baseline using the same text raters, compression point, budgets, and structural tokens as Q3DPress. This is a same-layer adaptation rather than the native SparseVLM pipeline.

\appsection{B}{Method Details}

The main Method section defines the complete two-stage \emph{construct-then-reduce} pipeline and its core equations. This section expands only the definitions, derivations, numerical rules, boundary cases, and complexity analysis stated briefly in the main paper. Secs.~B.1--B.3 provide the supplementary details of QGS, AGF, and SRP, respectively, while Sec.~B.4 summarizes shared numerical rules and computational complexity.

\appsubsection{B.1}{Query-Aware Group Selection}

\noindent\textbf{Text-rater construction.}
QGS constructs its text-rater set from the instruction-token positions following the visual span. Let $\mathcal{Q}$ denote these positions, and let $\mathbf{e}^{v}_i$ and $\mathbf{e}^{q}_t$ denote the input embeddings of visual content token $i$ and instruction token $t$. Following the visual-affinity criterion of \citet{zhang2025sparsevlm}, we normalize the visual--instruction embedding affinities over the corresponding instruction positions, producing an input-specific affinity distribution for every visual content token:
\begin{equation}
\eta_{i,t}
=
\frac{
\exp\!\left(
\left\langle\mathbf{e}^{v}_i,\mathbf{e}^{q}_t\right\rangle
\right)
}{
\sum_{r\in\mathcal{Q}}
\exp\!\left(
\left\langle\mathbf{e}^{v}_i,\mathbf{e}^{q}_r\right\rangle
\right)
},
\quad
i=1,\ldots,N,\quad t\in\mathcal{Q}.
\label{eq:appendix_normalized_affinity}
\end{equation}
QGS then retains the instruction positions whose mean affinity over the $N$ visual content tokens exceeds the average across $\mathcal{Q}$:
\begin{equation}
\mathcal{T}
=
\left\{
t\in\mathcal{Q}
\ \middle|\
\frac{1}{N}\sum_{i=1}^{N}\eta_{i,t}
>
\frac{1}{N|\mathcal{Q}|}
\sum_{r\in\mathcal{Q}}\sum_{i=1}^{N}\eta_{i,r}
\right\}.
\label{eq:appendix_text_selection}
\end{equation}
Because each visual token's affinities are normalized over $\mathcal{Q}$, the average mean affinity across instruction positions equals $1/|\mathcal{Q}|$. If $\mathcal{T}=\varnothing$, QGS retains the first instruction position attaining the largest mean affinity. The set $\mathcal{T}$ is recomputed for every input and reused by QGS and AGF; no fixed Top-$r$ or percentage threshold is used. Both modules uniformly average over the selected text raters and all attention heads, while each attention row remains normalized over its complete causal prefix.

\noindent\textbf{Closed-form removal effect.}
Using the notation of the main paper, let $\mathcal{P}_g=\{\kappa(i):i\in G_g\}$ denote the multimodal sequence positions occupied by group $G_g$. The quantities $\mathbf{o}_{t,h}$, $a_{t,h,g}$, and $\mathbf{b}_{t,h,g}$ denote the original attention output, group attention mass, and group Value contribution, respectively. Holding the current attention logits and Value vectors fixed, removing $\mathcal{P}_g$ leaves attention mass $1-a_{t,h,g}$ and Value contribution $\mathbf{o}_{t,h}-\mathbf{b}_{t,h,g}$. The renormalized attention output is therefore:
\begin{equation}
\mathbf{o}^{-g}_{t,h}
=
\frac{\mathbf{o}_{t,h}-\mathbf{b}_{t,h,g}}
{1-a_{t,h,g}}.
\label{eq:appendix_removed_readout}
\end{equation}
The group-removal effect is $\mathbf{o}_{t,h}-\mathbf{o}^{-g}_{t,h}$. Substituting Eq.~\eqref{eq:appendix_removed_readout} yields main-paper Eq.~(1):
\begin{equation}
\boldsymbol{\Delta}_{t,h,g}
=
\frac{
\mathbf{b}_{t,h,g}
-a_{t,h,g}\mathbf{o}_{t,h}
}{
1-a_{t,h,g}
}.
\label{eq:appendix_group_removal_effect}
\end{equation}
Equation~\eqref{eq:appendix_group_removal_effect} is exact for this frozen attention-row intervention before numerical clamping and requires no group-specific decoder forward. It does not recompute the output projection, residual pathway, MLP, or subsequent decoder blocks. The resulting $I_g$ is reused for QGS candidate selection, SRP necessity ordering, and final utility ranking. Accordingly, $I_g$ is a layer-local ranking signal for query-aware evidence selection rather than a causal effect on the answer.

\noindent\textbf{Head-wise normalization.}
For any Value-space vector $\mathbf{x}\in\mathbb{R}^{d_h}$, its root-mean-square is defined as:
\begin{equation}
\operatorname{RMS}(\mathbf{x})
=
\left(
\frac{1}{d_h}
\sum_{r=1}^{d_h}x_r^2
\right)^{1/2}.
\label{eq:appendix_rms_definition}
\end{equation}
Applying this definition to the $N$ visual content Value vectors in head $h$ gives the per-input scale used in main-paper Eq.~(2):
\begin{equation}
c_h
=
\left(
\frac{1}{N d_h}
\sum_{i=1}^{N}
\left\lVert\mathbf{V}_{h,\kappa(i)}\right\rVert_2^2
\right)^{1/2}.
\label{eq:appendix_head_scale}
\end{equation}
Here, $d_h$ is the Value dimension, and $c_h$ is computed only from visual content Value vectors; text and structural tokens are excluded. Consequently, the normalized score in main-paper Eq.~(2) is invariant to uniform rescaling of all visual Value vectors within an attention head. If fewer than $M$ groups are occupied, QGS retains all occupied groups.

\appsubsection{B.2}{Anchored Group Fusion}

\noindent\textbf{Anchor selection.}
The main paper defines the observation scores $\omega_i$, query-aware fusion weights $\pi_{i\mid g}$, and fused state $\bar{\mathbf{f}}_g$. AGF selects the highest-scoring observation in each candidate group as the anchor supplying its positional and spatial reference:
\begin{equation}
i_g^{a}
=
\operatorname*{arg\,max}_{i\in G_g}\omega_i.
\label{eq:appendix_agf_anchor}
\end{equation}
Ties are resolved by selecting the first maximizer in the original sequence order. If all observation scores in $G_g$ are zero, AGF uses uniform weights $\pi_{i\mid g}=1/|G_g|$. These rules make anchor selection and within-group fusion fully deterministic under fixed model states and input ordering, ensuring reproducible compression across repeated runs.

\noindent\textbf{Norm-aligned fusion.}
After computing $\bar{\mathbf{f}}_g$ in main-paper Eq.~(5), AGF rescales it using a stabilized anchor-to-fused norm ratio:
\begin{equation}
\widetilde{\mathbf{f}}_g
=
\bar{\mathbf{f}}_g
\frac{
\max\!\left(\left\lVert\mathbf{f}_{i_g^{a}}\right\rVert_2,\tau\right)
}{
\max\!\left(\left\lVert\bar{\mathbf{f}}_g\right\rVert_2,\tau\right)
}.
\label{eq:appendix_agf_norm_alignment}
\end{equation}
The clamp $\tau$ (Sec.~B.4) prevents division by zero; otherwise, the rescaled state matches the anchor norm. The evidence token uses $\widetilde{\mathbf{f}}_g$ as its hidden state and inherits the anchor's sequence position, model position ID, and world-space coordinate $\mathbf{p}_{i_g^{a}}$ before reinsertion.

\appsubsection{B.3}{Spatial-Aware Redundancy Pruning}

\noindent\textbf{Semantic similarity.}
The main paper defines the Gaussian 3D gate $w^{\mathrm{3D}}_{g,j}$ and directed suppression $r_{j\rightarrow g}$. The remaining semantic term is the cosine similarity between anchored states $\widetilde{\mathbf{f}}_g$ and $\widetilde{\mathbf{f}}_j$, clipped at zero with a lower-bounded norm product:
\begin{equation}
s^{\mathrm{sem}}_{g,j}
=
\max\left(
0,
\frac{
\widetilde{\mathbf{f}}_g^{\top}\widetilde{\mathbf{f}}_j
}{
\max\left(
\left\lVert\widetilde{\mathbf{f}}_g\right\rVert_2
\left\lVert\widetilde{\mathbf{f}}_j\right\rVert_2,
\epsilon
\right)}
\right).
\label{eq:appendix_srp_similarity}
\end{equation}
The outer maximum removes negative similarities; $\epsilon$ handles near-zero states and keeps $s^{\mathrm{sem}}_{g,j}$ within $[0,1]$.

\noindent\textbf{Redundancy aggregation.}
Given the directed suppression score $r_{j\rightarrow g}$ from main-paper Eq.~(7), SRP retains the strongest incoming score from the other candidates. For $|\mathcal{C}|>1$, the redundancy of candidate $g$ is
\begin{equation}
R_g
=
\max_{j\in\mathcal{C}\setminus\{g\}}
r_{j\rightarrow g}.
\label{eq:appendix_srp_redundancy}
\end{equation}
For a singleton candidate set, we define $R_g=0$; if $|\mathcal{C}|<K$, SRP retains all candidates. Because every factor in main-paper Eq.~(7) lies in $[0,1]$, both $r_{j\rightarrow g}$ and $R_g$ remain in this interval. The limiting case $\sigma\rightarrow\infty$ corresponds to the Global variant in Fig.~3(d). Consequently, $U_g=I_g(1-R_g)$ discounts rather than reverses QGS necessity, assigning high utility to query-relevant evidence that is not strongly suppressed by a nearby, semantically similar, more-necessary group.

\appsubsection{B.4}{Numerical Rules and Complexity}

\noindent\textbf{Numerical rules.}
Group-removal effects, scores, similarities, and distances use FP32; retained evidence tokens use the model dtype. We set $\tau=10^{-6}$ for attention-mass, head-scale, and state-norm clamps and $\epsilon=10^{-8}$ for fusion-weight and cosine normalization. Padding, text, and structural tokens are unchanged during sequence reconstruction.

\noindent\textbf{Computational complexity.}
Let $L$ denote the multimodal prefix length and $D=n_hd_h$ the hidden dimension. Text-rater construction requires $O(N|\mathcal{Q}|D)$ time, and the selected readouts and group-removal statistics require $O(|\mathcal{T}|LD)$. AGF adds $O(ND)$ time. With at most $M$ candidate groups, SRP requires $O(M^2D)$ time and $O(M^2)$ temporary storage.

QGS shares the same attention and Value tensors across all groups and therefore requires no group-specific decoder forwards. After the single compression step, subsequent decoder blocks process at most $K$ anchored evidence tokens together with the unchanged text and structural tokens, rather than the original $N$ visual content tokens.

\begin{table}[t!]
\centering
\scriptsize
\setlength{\tabcolsep}{2.6pt}
\renewcommand{\arraystretch}{0.95}
\begin{tabular*}{\textwidth}{@{\extracolsep{\fill}}lcccc@{}}
\toprule
Group score & ScanRefer & Scan2Cap & ScanQA & Avg. $\uparrow$ \\
\midrule
\rowcolor{tablegray}\multicolumn{5}{c}{\textit{Video-3D-LLM, 32 Frames, Retain 314 Tokens ($\downarrow$95\%, keep=0.05)}} \\
\rowcolor{oursrow}\textbf{Group-removal necessity} & \textbf{53.26} & \textbf{51.38} & \textbf{62.33} & \textbf{55.65} \\
Attention mass & 52.25 & 47.52 & 59.29 & 53.02 \\
\bottomrule
\end{tabular*}
\caption{Group-removal necessity versus attention-mass scoring on Video-3D-LLM at 5\% retention.}
\label{tab:appendix_necessity_attention}
\end{table}

\begin{table}[t!]
\centering
\scriptsize
\setlength{\tabcolsep}{2.6pt}
\renewcommand{\arraystretch}{0.95}
\resizebox{\textwidth}{!}{%
\begin{tabular}{@{}l c *{11}{c}@{}}
\toprule
Method & 3D-aware & \multicolumn{2}{c}{ScanRefer} & \multicolumn{2}{c}{Multi3DRefer} & \multicolumn{2}{c}{Scan2Cap} & \multicolumn{2}{c}{ScanQA} & SQA3D & \multicolumn{2}{c}{Avg. $\uparrow$} \\
\cmidrule(lr){3-4}\cmidrule(lr){5-6}\cmidrule(lr){7-8}\cmidrule(lr){9-10}\cmidrule(lr){11-11}\cmidrule(lr){12-13}
& & All@0.25 & All@0.5 & All@0.25 & All@0.5 & BLEU-4 & CIDEr & CIDEr & EM & All & Score & \% \\
\midrule
\rowcolor{tablegray}\multicolumn{13}{c}{\textit{32 Frames, Retain 627 Tokens ($\downarrow$90\%, keep=0.10)}} \\
\rowcolor{oursrow}\textbf{Q3DPress} & $\checkmark$ & \textbf{57.00} & \textbf{50.68} & \textbf{55.58} & \textbf{50.53} & \textbf{39.05} & \textbf{72.02} & \textbf{97.78} & \textbf{28.88} & \textbf{56.95} & \textbf{56.5} & \textbf{95.4} \\
SparseVLM-style (same layer) & $\times$ & 55.92 & 49.63 & 51.64 & 47.21 & 38.08 & 67.65 & 95.63 & 28.28 & 56.04 & 54.5 & 92.0 \\
\midrule
\rowcolor{tablegray}\multicolumn{13}{c}{\textit{32 Frames, Retain 314 Tokens ($\downarrow$95\%, keep=0.05)}} \\
\rowcolor{oursrow}\textbf{Q3DPress} & $\checkmark$ & \textbf{56.45} & \textbf{50.06} & \textbf{53.62} & \textbf{48.79} & \textbf{37.35} & \textbf{65.41} & \textbf{96.31} & \textbf{28.34} & \textbf{56.18} & \textbf{54.7} & \textbf{92.6} \\
SparseVLM-style (same layer) & $\times$ & 55.28 & 49.04 & 45.24 & 41.48 & 35.71 & 56.79 & 89.88 & 26.48 & 53.05 & 50.3 & 85.4 \\
\midrule
\rowcolor{tablegray}\multicolumn{13}{c}{\textit{32 Frames, Retain 157 Tokens ($\downarrow$97.5\%, keep=0.025)}} \\
\rowcolor{oursrow}\textbf{Q3DPress} & $\checkmark$ & \textbf{55.69} & \textbf{49.48} & \textbf{50.24} & \textbf{45.89} & \textbf{35.43} & \textbf{56.93} & \textbf{91.46} & \textbf{26.63} & \textbf{54.45} & \textbf{51.8} & \textbf{87.9} \\
SparseVLM-style (same layer) & $\times$ & 54.10 & 48.13 & 38.18 & 35.20 & 33.46 & 47.51 & 82.65 & 24.11 & 51.21 & 46.1 & 78.4 \\
\bottomrule
\end{tabular}%
}
\caption{Same-layer comparison with SparseVLM-style pruning on Video-3D-LLM.}
\label{tab:same_layer_sparsevlm}
\end{table}

\begin{table}[t!]
\centering
\scriptsize
\setlength{\tabcolsep}{2.6pt}
\renewcommand{\arraystretch}{0.95}
\resizebox{\textwidth}{!}{%
\begin{tabular}{@{}l c *{11}{c}@{}}
\toprule
Method & 3D-aware & \multicolumn{2}{c}{ScanRefer} & \multicolumn{2}{c}{Multi3DRefer} & \multicolumn{2}{c}{Scan2Cap} & \multicolumn{2}{c}{ScanQA} & SQA3D & \multicolumn{2}{c}{Avg. $\uparrow$} \\
\cmidrule(lr){3-4}\cmidrule(lr){5-6}\cmidrule(lr){7-8}\cmidrule(lr){9-10}\cmidrule(lr){11-11}\cmidrule(lr){12-13}
& & All@0.25 & All@0.5 & All@0.25 & All@0.5 & BLEU-4 & CIDEr & CIDEr & EM & All & Score & \% \\
\midrule
\rowcolor{tablegray}\multicolumn{13}{c}{\textit{16 Frames, All 3136 Tokens}} \\
\textbf{Video-3D-LLM}\tableonevenue{CVPR25} & N/A & 56.04 & 49.96 & 54.81 & 49.90 & 40.21 & 78.60 & 99.38 & 29.52 & 57.89 & 57.4 & 100.0 \\
\midrule
\rowcolor{tablegray}\multicolumn{13}{c}{\textit{16 Frames, Retain 314 Tokens ($\downarrow$90\%, keep=0.10)}} \\
FastV\tableonevenue{ECCV24} & $\times$ & \underline{53.42} & \underline{47.45} & 44.85 & 41.02 & 33.70 & 46.12 & 82.51 & 24.15 & 52.46 & 47.3 & 83.6 \\
VisPruner\tableonevenue{ICCV25} & $\times$ & 53.11 & 47.02 & \underline{47.63} & \underline{43.40} & 33.87 & \underline{51.22} & \underline{88.77} & \underline{26.10} & 53.65 & \underline{49.4} & \underline{87.0} \\
VisionZip\tableonevenue{CVPR25} & $\times$ & 53.12 & 47.01 & 45.93 & 41.91 & 34.01 & 50.34 & 86.39 & 25.11 & \underline{53.74} & 48.6 & 85.6 \\
DTC\tableonevenue{CVPR25} & $\checkmark$ & 52.90 & 46.77 & 43.73 & 39.93 & \underline{34.67} & \underline{51.22} & 85.47 & 25.54 & 53.17 & 48.2 & 84.8 \\
3DZip\tableonevenue{ECCV26} & $\checkmark$ & 52.81 & 46.67 & 47.16 & 43.08 & 31.97 & 39.53 & 84.52 & 25.22 & 53.40 & 47.2 & 83.6 \\
\rowcolor{oursrow}\textbf{Q3DPress} & $\checkmark$ & \textbf{54.30} & \textbf{48.31} & \textbf{51.80} & \textbf{47.29} & \textbf{37.34} & \textbf{64.89} & \textbf{95.40} & \textbf{28.34} & \textbf{56.01} & \textbf{53.7} & \textbf{94.1} \\
\midrule
\rowcolor{tablegray}\multicolumn{13}{c}{\textit{16 Frames, Retain 157 Tokens ($\downarrow$95\%, keep=0.05)}} \\
FastV\tableonevenue{ECCV24} & $\times$ & \underline{52.89} & \underline{46.75} & 39.82 & 36.49 & 32.35 & 37.33 & 76.75 & 22.05 & 49.99 & 43.8 & 77.8 \\
VisPruner\tableonevenue{ICCV25} & $\times$ & 52.11 & 46.03 & 41.68 & 37.91 & 32.67 & \underline{46.23} & \underline{82.59} & 23.98 & 51.24 & \underline{46.0} & \underline{81.1} \\
VisionZip\tableonevenue{CVPR25} & $\times$ & 52.46 & 46.46 & 38.49 & 35.23 & \underline{33.16} & 42.94 & 81.49 & 23.87 & 51.35 & 45.0 & 79.6 \\
DTC\tableonevenue{CVPR25} & $\checkmark$ & 52.18 & 45.99 & 37.35 & 34.22 & 32.23 & 42.17 & 79.27 & 23.14 & 50.58 & 44.1 & 77.9 \\
3DZip\tableonevenue{ECCV26} & $\checkmark$ & 52.79 & 46.62 & \underline{43.39} & \underline{39.68} & 31.73 & 37.50 & 82.24 & \underline{24.06} & \underline{52.00} & 45.6 & 80.8 \\
\rowcolor{oursrow}\textbf{Q3DPress} & $\checkmark$ & \textbf{53.83} & \textbf{47.85} & \textbf{48.65} & \textbf{44.38} & \textbf{36.07} & \textbf{58.64} & \textbf{90.74} & \textbf{26.37} & \textbf{53.96} & \textbf{51.2} & \textbf{89.8} \\
\midrule
\rowcolor{tablegray}\multicolumn{13}{c}{\textit{16 Frames, Retain 78 Tokens ($\downarrow$97.5\%, keep=0.025)}} \\
FastV\tableonevenue{ECCV24} & $\times$ & 51.80 & 45.77 & 33.40 & 30.66 & \underline{31.48} & 33.16 & 73.23 & 20.88 & 49.45 & 41.1 & 73.0 \\
VisPruner\tableonevenue{ICCV25} & $\times$ & 51.95 & 45.70 & 32.39 & 29.67 & 31.44 & \underline{38.11} & 77.57 & 22.91 & 48.51 & 42.0 & 74.3 \\
VisionZip\tableonevenue{CVPR25} & $\times$ & 51.90 & 45.65 & 30.31 & 28.02 & 30.94 & 35.02 & 73.48 & 21.09 & 49.02 & 40.6 & 71.9 \\
DTC\tableonevenue{CVPR25} & $\checkmark$ & 52.09 & 45.93 & 31.41 & 28.87 & 31.38 & 35.41 & 76.44 & 22.33 & 49.33 & 41.5 & 73.4 \\
3DZip\tableonevenue{ECCV26} & $\checkmark$ & \underline{52.49} & \underline{46.34} & \underline{38.00} & \underline{35.01} & 31.23 & 35.20 & \underline{81.23} & \underline{23.64} & \underline{50.78} & \underline{43.8} & \underline{77.5} \\
\rowcolor{oursrow}\textbf{Q3DPress} & $\checkmark$ & \textbf{52.98} & \textbf{46.99} & \textbf{43.78} & \textbf{39.97} & \textbf{34.09} & \textbf{48.52} & \textbf{83.64} & \textbf{24.04} & \textbf{52.83} & \textbf{47.4} & \textbf{83.6} \\
\bottomrule
\end{tabular}%
}
\caption{Performance comparison on Video-3D-LLM with 16-frame inputs.}
\label{tab:video3dllm_16frames}
\end{table}

\begin{table}[t!]
\centering
\scriptsize
\setlength{\tabcolsep}{2.6pt}
\renewcommand{\arraystretch}{0.95}
\resizebox{\textwidth}{!}{%
\begin{tabular}{@{}l c *{11}{c}@{}}
\toprule
Method & 3D-aware & \multicolumn{2}{c}{ScanRefer} & \multicolumn{2}{c}{Multi3DRefer} & \multicolumn{2}{c}{Scan2Cap} & \multicolumn{2}{c}{ScanQA} & SQA3D & \multicolumn{2}{c}{Avg. $\uparrow$} \\
\cmidrule(lr){3-4}\cmidrule(lr){5-6}\cmidrule(lr){7-8}\cmidrule(lr){9-10}\cmidrule(lr){11-11}\cmidrule(lr){12-13}
& & All@0.25 & All@0.5 & All@0.25 & All@0.5 & BLEU-4 & CIDEr & CIDEr & EM & All & Score & \% \\
\midrule
\rowcolor{tablegray}\multicolumn{13}{c}{\textit{8 Frames, All 1568 Tokens}} \\
\textbf{Video-3D-LLM}\tableonevenue{CVPR25} & N/A & 50.02 & 44.66 & 47.60 & 43.63 & 39.06 & 71.32 & 95.16 & 28.13 & 55.73 & 52.8 & 100.0 \\
\midrule
\rowcolor{tablegray}\multicolumn{13}{c}{\textit{8 Frames, Retain 157 Tokens ($\downarrow$90\%, keep=0.10)}} \\
FastV\tableonevenue{ECCV24} & $\times$ & 47.73 & 42.41 & 36.10 & 33.37 & 32.87 & 39.66 & 76.63 & 22.18 & 49.99 & 42.3 & 81.3 \\
VisPruner\tableonevenue{ICCV25} & $\times$ & 47.33 & 42.16 & 38.77 & 35.79 & 32.90 & 44.29 & \underline{83.40} & \underline{24.45} & \underline{52.15} & \underline{44.6} & \underline{85.2} \\
VisionZip\tableonevenue{CVPR25} & $\times$ & 47.31 & 42.04 & 37.24 & 34.34 & 32.66 & 43.21 & 82.38 & 23.74 & 52.03 & 43.9 & 83.8 \\
DTC\tableonevenue{CVPR25} & $\checkmark$ & 47.44 & 42.16 & 35.88 & 33.25 & \underline{33.18} & \underline{45.10} & 82.10 & 23.94 & 51.52 & 43.8 & 83.7 \\
3DZip\tableonevenue{ECCV26} & $\checkmark$ & \underline{47.86} & \underline{42.47} & \underline{39.73} & \underline{36.52} & 32.59 & 38.46 & 81.93 & 24.11 & 51.95 & 44.0 & 84.5 \\
\rowcolor{oursrow}\textbf{Q3DPress} & $\checkmark$ & \textbf{48.64} & \textbf{43.43} & \textbf{43.39} & \textbf{39.81} & \textbf{36.02} & \textbf{57.53} & \textbf{88.54} & \textbf{25.80} & \textbf{53.42} & \textbf{48.5} & \textbf{92.3} \\
\midrule
\rowcolor{tablegray}\multicolumn{13}{c}{\textit{8 Frames, Retain 78 Tokens ($\downarrow$95\%, keep=0.05)}} \\
FastV\tableonevenue{ECCV24} & $\times$ & 47.33 & 42.00 & 30.89 & 28.63 & 31.57 & 33.84 & 74.85 & 21.48 & 49.10 & 40.0 & 76.7 \\
VisPruner\tableonevenue{ICCV25} & $\times$ & 47.10 & 41.89 & 32.71 & 30.31 & \underline{32.22} & \underline{41.54} & 78.59 & 22.89 & 50.24 & 41.9 & 80.1 \\
VisionZip\tableonevenue{CVPR25} & $\times$ & \underline{47.39} & 42.02 & 29.83 & 27.58 & 31.75 & 37.68 & 76.42 & 21.80 & 49.90 & 40.5 & 77.4 \\
DTC\tableonevenue{CVPR25} & $\checkmark$ & 47.23 & 41.98 & 29.18 & 27.05 & 31.74 & 37.56 & 77.89 & 23.10 & 49.42 & 40.6 & 77.6 \\
3DZip\tableonevenue{ECCV26} & $\checkmark$ & 47.38 & \underline{42.05} & \underline{35.42} & \underline{32.79} & 31.47 & 35.16 & \underline{80.22} & \underline{23.32} & \underline{50.67} & \underline{42.1} & \underline{80.7} \\
\rowcolor{oursrow}\textbf{Q3DPress} & $\checkmark$ & \textbf{47.85} & \textbf{42.65} & \textbf{39.93} & \textbf{36.83} & \textbf{34.34} & \textbf{49.23} & \textbf{83.94} & \textbf{23.83} & \textbf{52.54} & \textbf{45.7} & \textbf{87.1} \\
\midrule
\rowcolor{tablegray}\multicolumn{13}{c}{\textit{8 Frames, Retain 39 Tokens ($\downarrow$97.5\%, keep=0.025)}} \\
FastV\tableonevenue{ECCV24} & $\times$ & 47.28 & 41.93 & 26.79 & 25.02 & 30.74 & 29.02 & 71.42 & 20.66 & 47.74 & 37.8 & 72.8 \\
VisPruner\tableonevenue{ICCV25} & $\times$ & 47.01 & 41.65 & 25.45 & 23.82 & \underline{31.91} & \underline{36.21} & 74.72 & 21.84 & 48.20 & 39.0 & 74.5 \\
VisionZip\tableonevenue{CVPR25} & $\times$ & 46.97 & 41.65 & 23.81 & 22.13 & 29.94 & 30.76 & 72.26 & 20.51 & 48.45 & 37.4 & 71.5 \\
DTC\tableonevenue{CVPR25} & $\checkmark$ & 47.25 & 41.91 & 24.36 & 22.74 & 30.07 & 31.50 & 75.10 & 22.01 & 48.34 & 38.1 & 73.0 \\
3DZip\tableonevenue{ECCV26} & $\checkmark$ & \underline{47.37} & \underline{42.03} & \underline{30.45} & \underline{28.23} & 30.28 & 31.78 & \underline{76.51} & \underline{22.33} & \underline{49.79} & \underline{39.9} & \underline{76.5} \\
\rowcolor{oursrow}\textbf{Q3DPress} & $\checkmark$ & \textbf{47.59} & \textbf{42.28} & \textbf{34.06} & \textbf{31.55} & \textbf{32.60} & \textbf{40.94} & \textbf{78.67} & \textbf{22.67} & \textbf{50.81} & \textbf{42.4} & \textbf{81.0} \\
\bottomrule
\end{tabular}%
}
\caption{Performance comparison on Video-3D-LLM with 8-frame inputs.}
\label{tab:video3dllm_8frames}
\end{table}

\begin{table}[t!]
\centering
\small
\setlength{\tabcolsep}{12pt}
\renewcommand{\arraystretch}{1.22}
\resizebox{\textwidth}{!}{%
\begin{tabular}{@{}l c *{8}{c}@{}}
\toprule
Method & 3D-aware & \multicolumn{2}{c}{VSI} & \multicolumn{2}{c}{ScanQA} & SQA3D & OpenEQA & \multicolumn{2}{c}{Avg. $\uparrow$} \\
\cmidrule(lr){3-4}\cmidrule(lr){5-6}\cmidrule(lr){7-7}\cmidrule(lr){8-8}\cmidrule(lr){9-10}
& & NA & MCA & CIDEr & EM & All & Acc. & Score & \% \\
\midrule
\rowcolor{tablegray}\multicolumn{10}{c}{\textit{16 Frames, All 3136 Tokens}} \\
\textbf{VLM-3R}\tabletwovenue{CVPR26} & N/A & 61.39 & 54.14 & 82.22 & 26.82 & 47.49 & 52.61 & 54.1 & 100 \\
\midrule
\rowcolor{tablegray}\multicolumn{10}{c}{\textit{16 Frames, Retain 314 Tokens ($\downarrow$90\%, keep=0.10)}} \\
FastV\tabletwovenue{ECCV24} & $\times$ & 49.14 & 41.73 & \underline{72.29} & \underline{23.76} & \underline{44.05} & 40.30 & 45.2 & 83.8 \\
VisPruner\tabletwovenue{ICCV25} & $\times$ & 48.75 & 41.53 & 70.51 & 22.80 & 43.14 & \textbf{45.25} & 45.3 & 84.0 \\
VisionZip\tabletwovenue{CVPR25} & $\times$ & 48.40 & 41.58 & 67.24 & 21.99 & 42.11 & 41.34 & 43.8 & 81.1 \\
DTC\tabletwovenue{CVPR25} & $\checkmark$ & \underline{52.15} & \underline{43.07} & 71.83 & 23.25 & 43.99 & 44.44 & \underline{46.5} & \underline{85.9} \\
3DZip\tabletwovenue{ECCV26} & $\checkmark$ & 47.06 & 39.00 & 70.60 & 22.87 & 42.74 & 42.11 & 44.1 & 81.6 \\
\rowcolor{oursrow}\textbf{Q3DPress} & $\checkmark$ & \textbf{53.93} & \textbf{43.39} & \textbf{75.56} & \textbf{24.56} & \textbf{44.84} & \underline{45.19} & \textbf{47.9} & \textbf{88.6} \\
\midrule
\rowcolor{tablegray}\multicolumn{10}{c}{\textit{16 Frames, Retain 157 Tokens ($\downarrow$95\%, keep=0.05)}} \\
FastV\tabletwovenue{ECCV24} & $\times$ & 47.43 & 39.39 & \underline{69.91} & \underline{22.91} & 42.54 & 37.16 & 43.2 & 80.1 \\
VisPruner\tabletwovenue{ICCV25} & $\times$ & 48.32 & 39.49 & 66.10 & 21.45 & \underline{42.65} & 40.95 & 43.2 & 80.0 \\
VisionZip\tabletwovenue{CVPR25} & $\times$ & 47.95 & 39.59 & 63.03 & 20.30 & 40.95 & 37.22 & 41.5 & 76.8 \\
DTC\tabletwovenue{CVPR25} & $\checkmark$ & \textbf{51.17} & \underline{40.24} & 67.95 & 21.86 & 42.31 & \underline{41.82} & \underline{44.2} & \underline{81.7} \\
3DZip\tabletwovenue{ECCV26} & $\checkmark$ & 47.84 & 38.76 & 68.51 & 22.42 & 42.03 & 40.88 & 43.4 & 80.4 \\
\rowcolor{oursrow}\textbf{Q3DPress} & $\checkmark$ & \underline{50.90} & \textbf{40.50} & \textbf{71.87} & \textbf{23.42} & \textbf{42.82} & \textbf{42.34} & \textbf{45.3} & \textbf{83.9} \\
\midrule
\rowcolor{tablegray}\multicolumn{10}{c}{\textit{16 Frames, Retain 78 Tokens ($\downarrow$97.5\%, keep=0.025)}} \\
FastV\tabletwovenue{ECCV24} & $\times$ & 47.19 & 37.18 & 66.71 & \underline{21.60} & \underline{41.69} & 35.82 & 41.7 & 77.2 \\
VisPruner\tabletwovenue{ICCV25} & $\times$ & 47.53 & 37.43 & 63.54 & 20.30 & 40.95 & 38.52 & 41.4 & 76.5 \\
VisionZip\tabletwovenue{CVPR25} & $\times$ & 47.40 & 36.42 & 58.04 & 18.27 & 39.81 & 34.02 & 39.0 & 71.9 \\
DTC\tabletwovenue{CVPR25} & $\checkmark$ & \textbf{50.20} & \textbf{39.01} & 65.00 & 20.98 & 41.40 & \underline{38.84} & \underline{42.6} & \underline{78.7} \\
3DZip\tabletwovenue{ECCV26} & $\checkmark$ & 48.32 & 37.15 & \underline{66.99} & 21.28 & 41.60 & 38.80 & 42.4 & 78.3 \\
\rowcolor{oursrow}\textbf{Q3DPress} & $\checkmark$ & \underline{48.87} & \underline{38.11} & \textbf{68.13} & \textbf{22.03} & \textbf{41.83} & \textbf{39.07} & \textbf{43.0} & \textbf{79.6} \\
\bottomrule
\end{tabular}%
}
\caption{Performance comparison on VLM-3R with 16-frame inputs.}
\label{tab:vlm3r_16frames}
\end{table}

\appsection{C}{Additional Experiments}

\appsubsection{C.1}{Group-Removal Score Validation}

To isolate the contribution of the closed-form group-removal necessity score $I_g$, we construct an attention-only variant that replaces $I_g$ wherever it is used in Q3DPress while leaving all remaining components unchanged. Using the main-paper notation $a_{t,h,g}$ for the total attention mass assigned to group $G_g$ by text rater $t$ and attention head $h$, the attention-only group score is
\begin{equation}
I_g^{\mathrm{attn}}
=
\frac{1}{|\mathcal{T}|n_h}
\sum_{t\in\mathcal{T}}
\sum_{h=1}^{n_h}
a_{t,h,g}.
\label{eq:appendix_attention_only_score}
\end{equation}
The attention-only variant substitutes $I_g^{\mathrm{attn}}$ for $I_g$ in QGS candidate selection, SRP necessity ordering, and the final utility computation. Physical-evidence grouping, text-rater selection, AGF observation scoring and fusion, semantic similarity, the Gaussian 3D gate, the compression point, and the visual content token budget remain unchanged. This controlled replacement isolates whether the group-removal effect provides a more informative group-ranking signal than attention mass alone.

Table~\ref{tab:appendix_necessity_attention} shows that the group-removal necessity score outperforms attention mass on all three benchmarks, improving ScanRefer by 1.01 points, Scan2Cap by 3.86 points, and ScanQA by 3.04 points. It raises the average score from 53.02 to 55.65, a gain of 2.63 points across grounding, captioning, and question answering. These consistent improvements support the main-paper motivation that attention mass alone does not fully characterize a group's contribution: the group-removal score additionally captures its Value contribution and the redistribution of attention after removal. The experiment therefore validates $I_g$ as a more effective group-ranking signal, without interpreting the layer-local score as a causal measure of the final answer.

\appsubsection{C.2}{SparseVLM-Style Comparison}

As noted in Sec.~A.4.3, native SparseVLM is excluded from the main comparisons because its progressive schedule yields different intermediate visual-token lengths, so matching final counts does not match integrated compute. We therefore adapt SparseVLM-style individual-token pruning to the Q3DPress compression point for a controlled same-layer comparison.

Under the same matched-budget protocol, both methods use the same Video-3D-LLM checkpoint, 32 sampled frames, prompts, text raters, compression point after Layer 2, final visual content token budgets, and unchanged structural tokens. The SparseVLM-style variant treats all 6,272 visual content tokens as individual candidates, ranks them using the same text-rater attention signal, and directly retains the Top-$K$ tokens. It does not use physical-evidence grouping, anchored group fusion, or spatial-aware redundancy pruning. This controlled setting compares the complete individual-token and physical-evidence compression frameworks under the same layer and final budgets, rather than isolating one Q3DPress component.

Table~\ref{tab:same_layer_sparsevlm} shows that Q3DPress outperforms the controlled SparseVLM-style baseline on all nine metrics at every token budget. Its Avg. Score advantage increases from 2.0 points at 10\% retention to 4.4 points at 5\% and 5.7 points at 2.5\%. The corresponding retained-performance margins grow from 3.4 to 7.2 and 9.5 percentage points, respectively. The widening gap under more aggressive compression indicates that treating spatially aligned cross-view observations as physical-evidence groups, consolidating complementary observations, and removing spatially localized redundancy preserve task-relevant evidence substantially more effectively than direct individual-token pruning under aggressive compression.

Overall, this experiment clarifies the SparseVLM comparison: native SparseVLM is omitted from the main tables because its progressive schedule cannot be matched by final token count alone, while under a controlled same-layer and matched-budget protocol, Q3DPress consistently outperforms SparseVLM-style individual-token pruning. The result does not claim superiority over the native progressive SparseVLM pipeline under integrated-compute matching.

\appsubsection{C.3}{Results Under Fewer Input Views}

The main paper evaluates 32-frame inputs. To examine robustness under reduced scene coverage and shorter visual sequences, we additionally evaluate Video-3D-LLM with 16 and 8 frames and VLM-3R with 16 frames. For each frame count, all methods follow the same matched-budget protocol and retain 10\%, 5\%, or 2.5\% of the corresponding uncompressed visual content token sequence. Text and structural tokens remain unchanged. Q3DPress uses the same compression point, voxel size $\delta$, spatial bandwidth $\sigma$, and intermediate-budget rule as in the main experiments; only the frame-dependent values of $N$, $M$, and $K$ change. Avg.\ Score follows the metric aggregation used in the main paper, while retained performance (\%) is computed relative to the uncompressed model at the same frame count.

For Video-3D-LLM with 16-frame inputs, the model processes 3,136 visual content tokens and 224 backbone-specific structural tokens. Applying the shared intermediate-budget rule gives $M=784$, while the final budgets $K\in\{314,157,78\}$ correspond to 10\%, 5\%, and 2.5\% retention, respectively. Q3DPress therefore follows the content-token compression schedule $3{,}136\rightarrow784\rightarrow K$, with all structural tokens retained throughout the compression process.

Table~\ref{tab:video3dllm_16frames} shows that Q3DPress achieves the best result on all nine metrics at every retention ratio. It preserves 94.1\%, 89.8\%, and 83.6\% of the corresponding uncompressed performance at 10\%, 5\%, and 2.5\% retention, exceeding the strongest baseline by 7.1, 8.7, and 6.1 percentage points, respectively. Its Avg.\ Score advantages are 4.3, 5.2, and 3.6 points across the three budgets. These consistent gains across grounding, captioning, and question answering show that query-aware physical-evidence compression remains effective when the input coverage and initial visual sequence are reduced by half.

With 8-frame Video-3D-LLM inputs, the model processes 1,568 visual content tokens and 112 structural tokens. The shared intermediate-budget rule gives $M=392$, and the final budgets $K\in\{157,78,39\}$ correspond to 10\%, 5\%, and 2.5\% retention. The resulting Q3DPress compression schedule is $1{,}568\rightarrow392\rightarrow K$, while all structural tokens remain unchanged.

Table~\ref{tab:video3dllm_8frames} shows that Q3DPress ranks first on all nine metrics at every token budget. It retains 92.3\%, 87.1\%, and 81.0\% of the corresponding uncompressed performance, outperforming the strongest baseline by 7.1, 6.4, and 4.5 percentage points at 10\%, 5\%, and 2.5\% retention, respectively. The corresponding Avg.\ Score gains are 3.9, 3.6, and 2.5 points. Although the absolute scores decrease because eight frames provide substantially less scene coverage than the main 32-frame setting, Q3DPress maintains a consistent advantage over both general-purpose and 3D-aware compressors.

For VLM-3R with 16-frame inputs, the model processes 3,136 visual content tokens. Using the same Q3DPress configuration gives an intermediate budget of $M=784$ and final budgets $K\in\{314,157,78\}$, corresponding to 10\%, 5\%, and 2.5\% retention. The resulting content-token compression schedule is therefore $3{,}136\rightarrow784\rightarrow K$.

Table~\ref{tab:vlm3r_16frames} shows that Q3DPress achieves the highest Avg.\ Score at all three retention ratios, preserving 88.6\%, 83.9\%, and 79.6\% of the corresponding uncompressed performance. It exceeds the strongest baseline, DTC, by 1.4, 1.1, and 0.4 Avg.\ Score points, equivalent to retained-performance margins of 2.7, 2.2, and 0.9 percentage points, respectively. At the tightest 2.5\% budget, DTC slightly leads on VSI-Bench (similar to the 32-frame NA subset in Table~2), where uniform scene-wide voxel coverage can partially offset extreme token scarcity for global spatial estimates, while Q3DPress still achieves the highest overall average via stronger ScanQA, SQA3D, and OpenEQA scores. Because the two backbones use different benchmark suites, the smaller margins on VLM-3R should not be attributed solely to coordinate quality.

\Needspace{5\baselineskip}
Across all three reduced-frame settings, Q3DPress achieves the highest Avg.\ Score at every tested retention ratio. Its advantage persists as the initial uncompressed visual sequence decreases from 6,272 tokens in the main 32-frame setting to 3,136 and 1,568 tokens, demonstrating that the benefit of query-aware physical-evidence compression is not limited to long, densely sampled visual sequences. The lower absolute scores under fewer frames reflect the expected loss of scene coverage rather than any change in the compression protocol across the evaluated frame counts and token budgets.

\appsubsection{C.4}{Inference Efficiency}

The main paper evaluates the performance--efficiency trade-off using the TTFT results in Fig.~3(a). Here, we provide the corresponding detailed efficiency comparison by additionally reporting KV-cache size and peak GPU memory. Following Fig.~3(a), we compare the uncompressed Video-3D-LLM with the three evaluated 3D-aware compressors, DTC, 3DZip, and Q3DPress, under the primary 32-frame setting. All compressed methods retain 627 visual content tokens, corresponding to 10\% retention, while text and structural tokens remain unchanged.

\setcounter{topnumber}{3}
\renewcommand{\topfraction}{0.95}
\renewcommand{\textfraction}{0.05}
\begin{table}[t!]
\centering
\small
\setlength{\tabcolsep}{10pt}
\renewcommand{\arraystretch}{0.96}
\resizebox{\textwidth}{!}{%
\begin{tabular}{@{}l c c c c c c c@{}}
\toprule
Method & 3D-aware & Token & LM-side TTFT (ms) $\downarrow$ & KV Cache (MiB) $\downarrow$ & GPU Mem (GiB) $\downarrow$ & Avg. Score $\uparrow$ & \% $\uparrow$ \\
\midrule
\rowcolor{tablegray}\multicolumn{8}{c}{\textit{32 Frames, All 6272 Tokens}} \\
\textbf{Video-3D-LLM}\tableonevenue{CVPR25} & N/A & 6272 & 680.8 & 370.1 & 23.20 & 59.5 & 100.0 \\
\midrule
\rowcolor{tablegray}\multicolumn{8}{c}{\textit{32 Frames, Retain 627 Tokens ($\downarrow$90\%, keep=0.10)}} \\
DTC\tableonevenue{CVPR25} & $\checkmark$ & 627 & \underline{186.1} & \underline{37.1} & \textbf{17.63} & \underline{51.9} & \underline{88.0} \\
3DZip\tableonevenue{ECCV26} & $\checkmark$ & 627 & 236.5 & \textbf{36.9} & \textbf{17.63} & 49.8 & 85.1 \\
\rowcolor{oursrow}\textbf{Q3DPress} & $\checkmark$ & 627 & \textbf{157.5} & \textbf{36.9} & \underline{17.88} & \textbf{56.5} & \textbf{95.4} \\
\bottomrule
\end{tabular}%
}
\caption{Inference efficiency on Video-3D-LLM at 10\% retention (single A800 GPU, cached visual inputs).}
\label{tab:video3dllm_efficiency_appendix}
\end{table}

For a fair comparison, all methods use the same Video-3D-LLM checkpoint, sampled frames, prompts, cached visual features, and token-aligned world coordinates. Each compressor retains its native compression point, and its online compression overhead is included in the reported TTFT. Thus, unlike the matched-budget task comparisons, the efficiency measurement directly captures the different amounts of computation induced by each method's original compression schedule.

The Video-3D-LLM measurements in this subsection use batch size 1, FP16 inference, and a single NVIDIA A800-SXM4-80GB GPU. Timing starts after the visual encoder has completed and ends when the first output token is produced. Because the same visual features and token-aligned coordinates are cached for all methods, video decoding, visual encoding, and coordinate construction are excluded from the measured interval. The reported TTFT includes online token compression, all decoder blocks, the language-model head, and KV-cache compaction. We first run eight warm-up inputs and then average synchronized-CUDA-event measurements over a fixed set of 56 evaluation inputs. The same inputs and data order are used for every method. KV-cache size and peak GPU memory are measured over the same inference interval as TTFT. The Avg. Score and retained-performance columns reproduce the complete benchmark results from Table~1 of the main paper and are not computed over the 56 profiling inputs.

Table~\ref{tab:video3dllm_efficiency_appendix} shows that Q3DPress achieves the strongest performance--efficiency trade-off among the evaluated 3D-aware compressors. Its TTFT is 157.5 ms, which is 15.4\% lower than DTC and 33.4\% lower than 3DZip, while its Avg. Score is higher by 4.6 and 6.7 points, respectively. Relative to the uncompressed model, Q3DPress reduces TTFT from 680.8 to 157.5 ms, corresponding to a 76.9\% reduction or a $4.32\times$ speedup, while preserving 95.4\% of the original performance.

Q3DPress reduces the KV cache from 370.1 to 36.9 MiB (90.0\%) and peak GPU memory from 23.20 to 17.88 GiB (22.9\%). Its cache matches 3DZip and is 0.2 MiB below DTC. Its 17.88-GiB peak memory is 0.25 GiB above both baselines. Nevertheless, Q3DPress combines stronger retained performance and lower TTFT with comparable cache and memory use.

\FloatBarrier
\raggedbottom
\appsubsection{C.5}{Why Two-Stage Compression Adds Minimal Online Overhead}
A natural question for Q3DPress's two-stage design is whether 3D grouping, closed-form group scoring, anchored fusion, and 3D-gated pruning introduce online overhead that offsets downstream prefill savings. Profiling VLM-3R on VSI-Bench at 5\% retention (6,272 to 314 tokens; single A100 GPU, batch size 1, 8 warm-up and 56 timed inputs) shows that this is not the case (Table~\ref{tab:modulecost}). The entire pipeline adds only \textbf{21.56 ms} per query (P95: 24.63 ms), including sequence and KV-cache compaction. In particular, grouping, AGF, SRP, and cache updates together take \textbf{4.94 ms} ($<$5 ms), confirming that physical-evidence fusion and spatial redundancy pruning are virtually free, while QGS accounts for 16.62 ms (77.1\%) for its single closed-form readout.

\begin{center}
\begin{minipage}{\linewidth}
\centering
\scriptsize
\setlength{\tabcolsep}{4pt}
\renewcommand{\arraystretch}{1.04}
\begin{tabular*}{\textwidth}{@{\extracolsep{\fill}}lrr@{}}
\toprule
Operation & Mean (ms) & P95 (ms) \\
\midrule
Initialization and grouping & 1.25 & 1.81 \\
QGS & 16.62 & 19.70 \\
AGF (selection and fusion) & 2.07 & 2.66 \\
SRP & 0.81 & 1.38 \\
Sequence and cache updates & 0.81 & 1.37 \\
\midrule
\rowcolor{oursrow}\textbf{Total per query} & \textbf{21.56} & \textbf{24.63} \\
\bottomrule
\end{tabular*}
\captionof{table}{VLM-3R online compression-time breakdown at 5\% retention (single A100 GPU, cached visual inputs).}
\label{tab:modulecost}
\end{minipage}
\end{center}

Placed in system-level context on the same 56 inputs, this 21.56 ms overhead amounts to just 15.6\% of cached LM-side TTFT (137.9 ms), 1.2\% of uncached model-pipeline TTFT (1,866.4 ms mean / 1,734.6 ms median, covering visual encoding and 3D reconstruction), and 0.25\% of end-to-end wall time (8,553.5 ms, including video decoding and full generation). Because visual encoding and 3D reconstruction are one-time, query-independent scene costs whereas LM prefill recurs for every question, Q3DPress accelerates the recurring per-query bottleneck at negligible online cost.

\appsubsection{C.6}{Consistency Across Higher Budgets and Stronger 3D Baselines}
Main-paper Tables~1 and~2 focus on aggressive compression (2.5\%--10\%). To confirm that shifting the compression unit to query-aware physical evidence is not an artifact of extreme budgets or specific baselines, we further evaluate moderate budgets (15\% and 25\%, i.e., 941 and 1,568 tokens; 882 on 67 shorter VLM-3R ScanQA inputs) and compare directly against the recent 3D-aware pruner \textbf{SeGPruner}~\cite{li2026segpruner} across 5\%--25\%. Using the five-metric mean per backbone (ScanQA and SQA3D on both; plus Scan2Cap on Video-3D-LLM and VSI-Bench on VLM-3R) under official scorers, Table~\ref{tab:higherbudget} shows that Q3DPress ranks \textbf{first on every backbone and budget}.

\begin{center}
\begin{minipage}{\linewidth}
\centering
\scriptsize
\setlength{\tabcolsep}{4pt}
\renewcommand{\arraystretch}{1.04}
\begin{tabular*}{\textwidth}{@{\extracolsep{\fill}}lrrrr@{}}
\toprule
& \multicolumn{2}{c}{Video-3D-LLM} & \multicolumn{2}{c}{VLM-3R} \\
\cmidrule(lr){2-3}\cmidrule(lr){4-5}
\rowcolor{tablegray}\multicolumn{5}{c}{\textit{Higher Retention Budgets (15\% and 25\%)}} \\
Method & 15\% & 25\% & 15\% & 25\% \\
\midrule
FastV & 54.88 & 58.22 & \underline{52.01} & \underline{54.26} \\
VisPruner & 55.00 & 57.53 & 50.60 & 52.40 \\
VisionZip & 54.87 & 57.39 & 49.66 & 52.74 \\
DTC & \underline{55.69} & \underline{58.31} & 51.86 & 52.33 \\
3DZip & 49.77 & 52.45 & 45.97 & 46.38 \\
SeGPruner & 52.51 & 55.48 & 50.55 & 51.15 \\
\rowcolor{oursrow}\textbf{Q3DPress} & \textbf{60.51} & \textbf{61.40} & \textbf{53.19} & \textbf{54.36} \\
\midrule
\rowcolor{tablegray}\multicolumn{5}{c}{\textit{Aggressive Retention Budgets (5\% and 10\%, SeGPruner vs.\ Q3DPress)}} \\
Method & 5\% & 10\% & 5\% & 10\% \\
\midrule
SeGPruner & 45.00 & 50.45 & 45.41 & 47.78 \\
\rowcolor{oursrow}\textbf{Q3DPress} & \textbf{56.72} & \textbf{58.94} & \textbf{48.17} & \textbf{50.98} \\
\bottomrule
\end{tabular*}
\captionof{table}{Five-metric subset means across 5\%--25\% retention, including SeGPruner. \textbf{Bold} and \underline{underline} mark the best and runner-up.}
\label{tab:higherbudget}
\end{minipage}
\end{center}

Even when budgets are relaxed to 15\% and 25\%, Q3DPress still outperforms the runner-up DTC by \textbf{+4.82 / +3.09} on Video-3D-LLM and FastV by \textbf{+1.18 / +0.10} on VLM-3R. Against SeGPruner across 5\%/10\%/15\%/25\%, Q3DPress achieves sustained margins of \textbf{+11.72 / +8.49 / +8.00 / +5.92} on Video-3D-LLM and \textbf{+2.76 / +3.20 / +2.64 / +3.21} on VLM-3R, confirming that query-aware physical-evidence compression outperforms geometry-only pruning across the entire compression spectrum.

\appsubsection{C.7}{Validating Within-Group Fusion and Voxel Resolution}
A central claim of Stage~I (Fig.~1(b)) is that multi-view observations of the same physical region carry complementary cues that are lost if only a single token is retained. Isolating AGF on Video-3D-LLM at 5\% retention (SRP disabled, fixed anchors; four-metric mean over ScanQA and Scan2Cap) directly validates this premise (Table~\ref{tab:fusevoxel}): AGF beats single-anchor retention across \emph{every} voxel scale by \textbf{+0.43 to +0.75} (mean \textbf{+0.60}). Moreover, while uniform averaging is competitive at fine, locally homogeneous voxels (0.05--0.10 m), \textbf{query-aware AGF surpasses uniform averaging} once voxels become coarser and more heterogeneous (0.15--0.20 m), confirming the robustness of query-conditioned weighting.

\begin{center}
\begin{minipage}{\linewidth}
\centering
\scriptsize
\setlength{\tabcolsep}{4pt}
\renewcommand{\arraystretch}{1.04}
\begin{tabular*}{\textwidth}{@{\extracolsep{\fill}}lrrrr@{}}
\toprule
Voxel size & Anchor only & Uniform mean & Query-aware AGF & AGF gain over anchor \\
\midrule
0.05 m & 53.21 & \textbf{54.17} & \underline{53.96} & \textbf{+0.75} \\
0.10 m & 53.06 & \textbf{54.02} & \underline{53.49} & \textbf{+0.43} \\
0.15 m & 54.22 & \underline{54.51} & \textbf{54.74} & \textbf{+0.52} \\
0.20 m & 55.04 & \underline{55.64} & \textbf{55.73} & \textbf{+0.70} \\
\bottomrule
\end{tabular*}
\captionof{table}{Within-group fusion ablation on Video-3D-LLM at 5\% retention with SRP disabled (four-metric mean).}
\label{tab:fusevoxel}
\end{minipage}
\end{center}

This analysis also justifies our default voxel size $\delta=0.10\,\mathrm{m}$. In a full two-stage sweep at 5\% retention ($\sigma=0.4\,\mathrm{m}$ fixed), Q3DPress stays within a narrow 1.2--1.5 point band across a $4\times$ change in voxel size (five-metric means: 55.90--57.12 on Video-3D-LLM; 48.17--49.71 on VLM-3R). However, at 0.20 m under a 10\% budget (627 tokens), 52 VSI-Bench scenes and one ScanQA scene (560 voxels) have fewer than 627 occupied voxels, making $\delta=0.10\,\mathrm{m}$ the principled operating point that preserves fine granularity, stable accuracy, and budget feasibility.

\appsubsection{C.8}{Quantitative Proof of Query-Conditioned 3D Selection}
While Fig.~4 and Sec.~D illustrate query-conditioned selection qualitatively, a core claim of our paper (Fig.~1(a)) is that Q3DPress systematically adapts retained 3D evidence to different questions on the same scene without sacrificing stability. Testing this on 71 fixed ScanQA scenes (32 views, 774 runs, 3,153 cross-question pairs, and 71 repeat pairs on Video-3D-LLM at 5\% retention; Table~\ref{tab:querysets}) cleanly separates the competing paradigms via set overlap $|A\cap B|/\min(|A|,|B|)$ and Jaccard similarity $|A\cap B|/|A\cup B|$ on both anchor patches and their 0.10 m world-coordinate voxels.

Geometry- and visual-only baselines (VisPruner, VisionZip, DTC, SeGPruner) exhibit \textbf{100.00\%} cross-question overlap, returning identical tokens regardless of the query; 3DZip is likewise nearly static (98.30\%) while losing determinism on identical repeats (98.78\%). Conversely, FastV adapts to queries (82.22\%), but its ungrouped 2D pruning incurs severe accuracy drops (Tables~1 and~2). \textbf{Q3DPress achieves both stability and adaptability}: it is \textbf{100.00\% deterministic} on repeated queries yet dynamically reallocates \textbf{14.48\% of anchors} (Jaccard 74.90\%) and \textbf{12.02\% of 3D voxels} (Jaccard 78.45\%) across different questions, directly confirming that it preserves a shared scene backbone while steering budget toward query-relevant physical evidence.

\begin{center}
\begin{minipage}{\linewidth}
\centering
\scriptsize
\setlength{\tabcolsep}{4pt}
\renewcommand{\arraystretch}{1.04}
\begin{tabular*}{\textwidth}{@{\extracolsep{\fill}}lrrrrrr@{}}
\toprule
& \multicolumn{3}{c}{Anchor patch} & \multicolumn{3}{c}{Anchor-coordinate voxel} \\
\cmidrule(lr){2-4}\cmidrule(lr){5-7}
Method & Repeat & Cross & Jaccard & Repeat & Cross & Jaccard \\
\midrule
FastV & 100.00 & 82.22 & 70.65 & 100.00 & 83.67 & 72.10 \\
VisPruner & 100.00 & 100.00 & 100.00 & 100.00 & 100.00 & 100.00 \\
VisionZip & 100.00 & 100.00 & 100.00 & 100.00 & 100.00 & 100.00 \\
DTC & 100.00 & 100.00 & 100.00 & 100.00 & 100.00 & 100.00 \\
3DZip & 98.78 & 98.30 & 96.73 & 98.81 & 98.33 & 96.75 \\
SeGPruner & 100.00 & 100.00 & 100.00 & 100.00 & 100.00 & 100.00 \\
\midrule
\rowcolor{oursrow}\textbf{Q3DPress} & \textbf{100.00} & \textbf{85.52} & \textbf{74.90} & \textbf{100.00} & \textbf{87.98} & \textbf{78.45} \\
\bottomrule
\end{tabular*}
\captionof{table}{Set overlap (\%) on 71 fixed ScanQA scenes (3,153 cross-question pairs) at 5\% retention.}
\label{tab:querysets}
\end{minipage}
\end{center}

\appsection{D}{Additional Visualization}

Figs.~\ref{fig:appendix_query_aware_evidence} and~\ref{fig:appendix_query_aware_evidence_part2} extend main-paper Fig.~4 with sixteen DTC--Q3DPress comparisons at the same token budget. Purple boxes mark query-relevant regions; compressed scenes show retained evidence. Each example includes the question, ground truth, and predictions across representative attribute, counting, and spatial-relation queries.

\begin{center}\begin{minipage}{\linewidth}
\centering
\includegraphics[width=\textwidth,height=0.55\textheight,keepaspectratio]{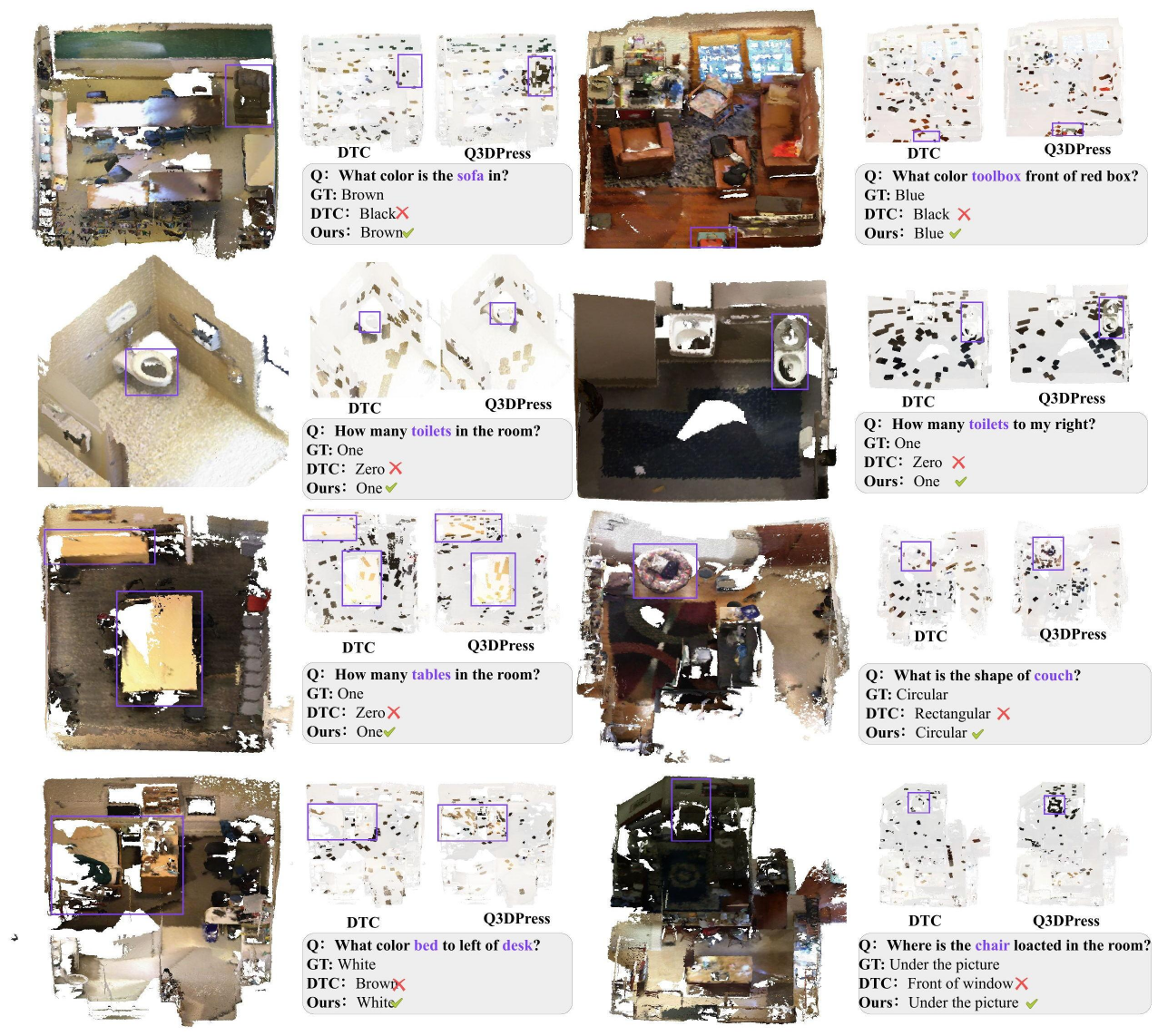}
\captionof{figure}{Additional visualization of physical evidence retained by DTC and Q3DPress (Part I).}
\label{fig:appendix_query_aware_evidence}
\end{minipage}\end{center}

Figure~\ref{fig:appendix_query_aware_evidence} compares object attributes, counting, and relation-conditioned object identification. In the sofa-color, toolbox-color, couch-shape, and bed-color examples, DTC retains evidence insufficiently aligned with the queried object, whereas Q3DPress preserves the corresponding local details. The toilet- and table-counting examples show that DTC may discard or confuse spatially distinct instances, leading to zero or over-counted predictions. Q3DPress instead retains the relevant instances and produces correct counts. For relation-conditioned queries, including the toolbox in front of the red box and the chair below the picture, Q3DPress preserves the target and relational context needed for identification.

Figure~\ref{fig:appendix_query_aware_evidence_part2} further compares object attributes and spatial relations. For the cutter, bag, trash can, table, and sofa-chair queries, Q3DPress retains evidence aligned with the object and preserves the required color or shape cues. The relation queries provide a clearer contrast: DTC predicts a desk above the shelf, a refrigerator right of the sink, and a cabinet right of the toilet paper; Q3DPress instead retains the reference and target regions and identifies the window, washing machine, and toilet. These examples show that query-aware physical-evidence compression preserves object appearance and spatial context.

\begin{center}\begin{minipage}{\linewidth}
\centering
\includegraphics[width=\textwidth,height=0.67\textheight,keepaspectratio]{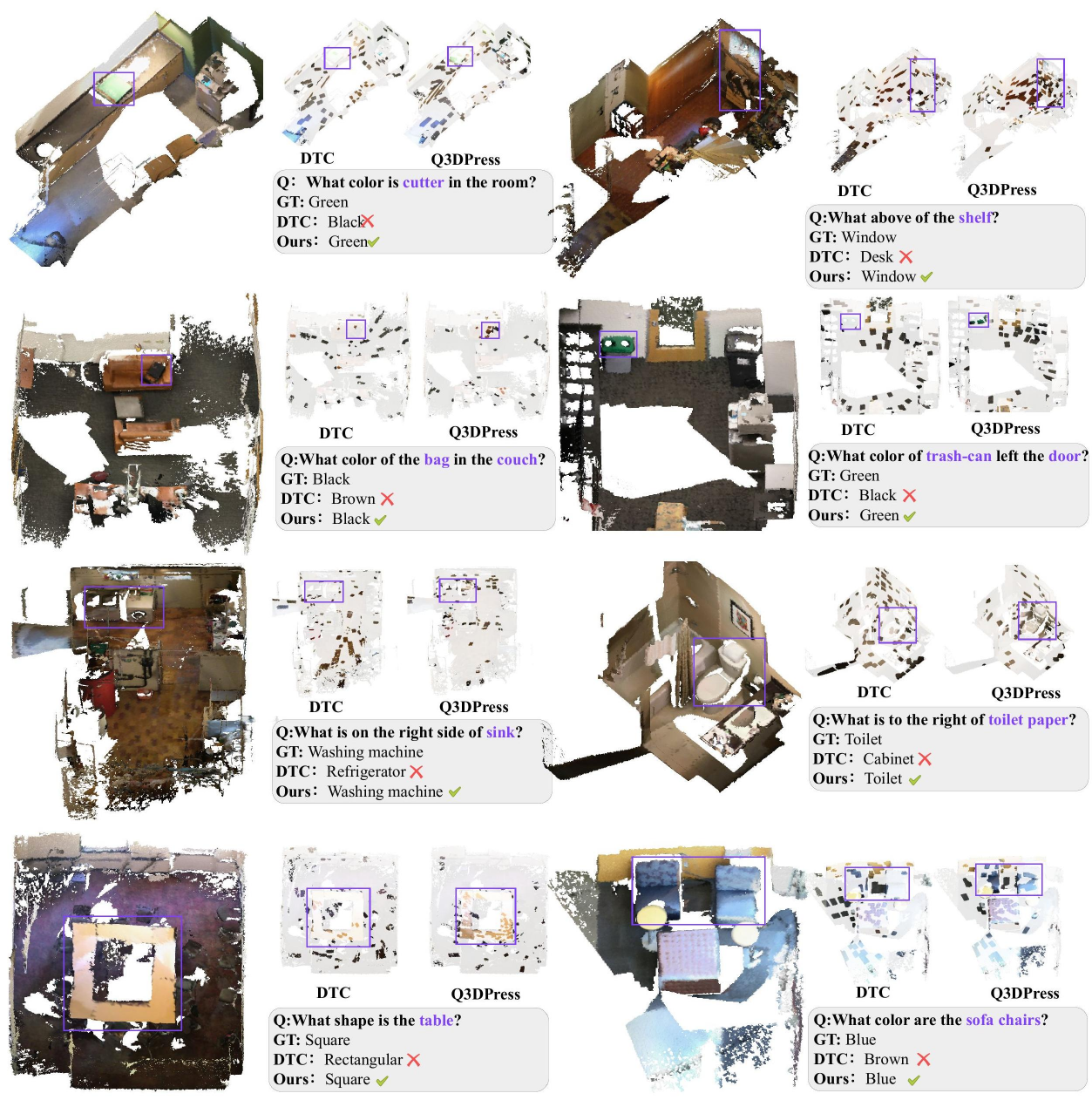}
\captionof{figure}{Additional visualization of physical evidence retained by DTC and Q3DPress (Part II).}
\label{fig:appendix_query_aware_evidence_part2}
\end{minipage}\end{center}

Across the sixteen supplementary examples, Q3DPress consistently retains evidence aligned with the queried objects and their spatial context, while DTC often preserves semantically plausible but query-irrelevant regions. The attribute and counting cases qualitatively support the value of query-aware evidence construction and preserving spatially distinct instances, while the relation cases show the importance of retaining both target and reference evidence. These examples complement, rather than replace, the quantitative comparisons in the main paper and Sec.~C.

\appsection{E}{Limitations}

Q3DPress has several limitations. Its QGS score measures a frozen, layer-local attention-row intervention rather than a causal effect on the final answer. The method also relies on token-aligned world coordinates; reconstruction noise may split one region or distort the distances used by QGS and SRP. Because compression is query-aware, the first three decoder blocks and compressed evidence sequence must be recomputed for each new query, preventing direct reuse of a single compressed scene representation. Finally, evaluation covers two 3D-VLMs and mainly indoor benchmarks; robustness to outdoor or dynamic scenes, geometry perturbations, long-horizon interaction, and other tokenizers remains open.

\appsection{F}{Broader Impacts}

Q3DPress offers a practical path to more efficient 3D-VLM deployment by reducing the visual tokens processed by subsequent decoder blocks without retraining or modifying the backbone. Its training-free and plug-and-play design lowers inference latency, KV-cache memory, and computational demand, simplifying integration into existing multi-view 3D-VLMs. By compressing query-aware physical evidence rather than isolated visual tokens, Q3DPress can preserve evidence relevant to the current task while removing cross-view and local redundancy under limited token budgets. These properties may improve the responsiveness and accessibility of embodied assistants, robotics, and spatial question-answering systems on resource-constrained hardware, while reducing the energy cost of repeated inference. Nevertheless, compression may discard evidence required for rare objects, ambiguous relations, or safety-critical decisions and may inherit errors from vision, geometry, language models, and training data. Practical deployments should therefore validate performance in the target environment, protect sensitive scene data, monitor uncertainty and failure cases, and provide an uncompressed fallback or human oversight when decisions carry material risk.

\end{document}